%% file: iclr2027_conference.tex
\documentclass{article} % For LaTeX2e
\usepackage{iclr2027_conference,times}

\input{math_commands.tex}

\usepackage{hyperref}
\usepackage{url}
\usepackage{booktabs}
\usepackage{graphicx}

\usepackage{booktabs}

\usepackage{graphicx}
\usepackage{subcaption}

\title{Multiscale Surface Equilibrium Responses for Unified 3D Anomaly Detection}

\author{%
GiJeong Park$^{1}$, Geonho Kim$^{1}$
YoungJoon Yoo$^{1,2}$\thanks{Corresponding author.}\\
$^{1}$Department of Artificial Intelligence,
Chung-Ang University, Seoul, Korea\\
$^{2}$SNUAILAB Co., Ltd., Seoul, Korea\\
{\ttfamily\small \{skdmlqnsrlt,rjsgh2250,yjyoo3312\}@cau.ac.kr}
}

\newcommand{\yj}[1]{{\color{black}#1}}
\newcommand{\gj}[1]{{\color{black}#1}}

\iclrfinalcopy % Uncomment for camera-ready version, but NOT for submission.
\begin{document}

\maketitle

\begin{abstract}

\yj{Two geometric deviations of the same magnitude can carry different evidence of a defect: a narrow bump is often anomalous where a broad variation is not.}
Reliable 3D anomaly detection \yj{therefore} requires interpreting
% the spatial pattern of geometric deviations relative to normal shape variation.
\yj{not only the size of a deviation but its} spatial pattern\yj{,} relative to \yj{the variation observed in} normal shape\yj{s}.
We propose a unified framework that uses a nominal surface as the analysis domain and represents each query through four multiscale equilibrium responses.
Signed query-to-surface discrepancies are lifted into a scalar field, and
screened-Poisson equilibria
\yj{reveal}
how this field responds to increasing spatial coupling.
This four-channel decomposition \yj{is exactly additive: it} preserves the input discrepancy while exposing its structure across spatial scales.
\yj{A single} geometry-conditioned Gaussian
\yj{potential, shared across categories and trained only on normal scans, evaluates}
the joint responses \yj{against the variation expected at each surface location}.
Anomaly scores measure the energy gap from the expected normal response, assigning high cost to departures along directions with little normal variation.
\yj{Despite using one shared model per dataset, our method surpasses not only unified baselines but also the strongest category-specific methods: it achieves}
point-level AUROC
of 92.7\% and 97.2\% \yj{on} Real3D-AD and Anomaly-ShapeNet\yj{, exceeding the previous best by 4.9 and 3.6 points}, respectively\yj{, while also attaining the best mean object-level AUROC among unified methods on both benchmarks}. Code will be made publicly available at the 
\href{https://github.com/memoryii/Multiscale-Surface-Equilibrium-Responses-for-Unified-3D-Anomaly-Detection-ICLR-2027-}{MSER repository}.
\end{abstract}

\section{Introduction}
\label{sec:introduction}

3D anomaly detection aims to identify defective objects and localize
% their
defects using
% normal examples for training.
\yj{only} normal examples.
Recent methods learn normal representations through point-offset prediction~\citep{ye2025po3ad} and geometry-aware reconstruction~\citep{cheng2025mc3d,kim2026sedir}, with unified models extending
% learning
across object categories.
These advances highlight the value of geometric structure,
\yj{yet they share a common indirection: the measured query is compared to a learned reconstruction or embedding of it, so where the query actually departs from a normal shape, and over what spatial extent, is not necessarily represented explicitly.}
\yj{Unified models further trade per-category accuracy for generality.}
\yj{We ask whether making} the spatial structure of measured discrepancies explicit\yj{,} and \yj{evaluating} it against the variation observed in normal scans\yj{, can close both gaps}.

\begin{figure}[t]
  \centering

  \includegraphics[width=0.9\linewidth, trim={0 300 0 0mm},clip]{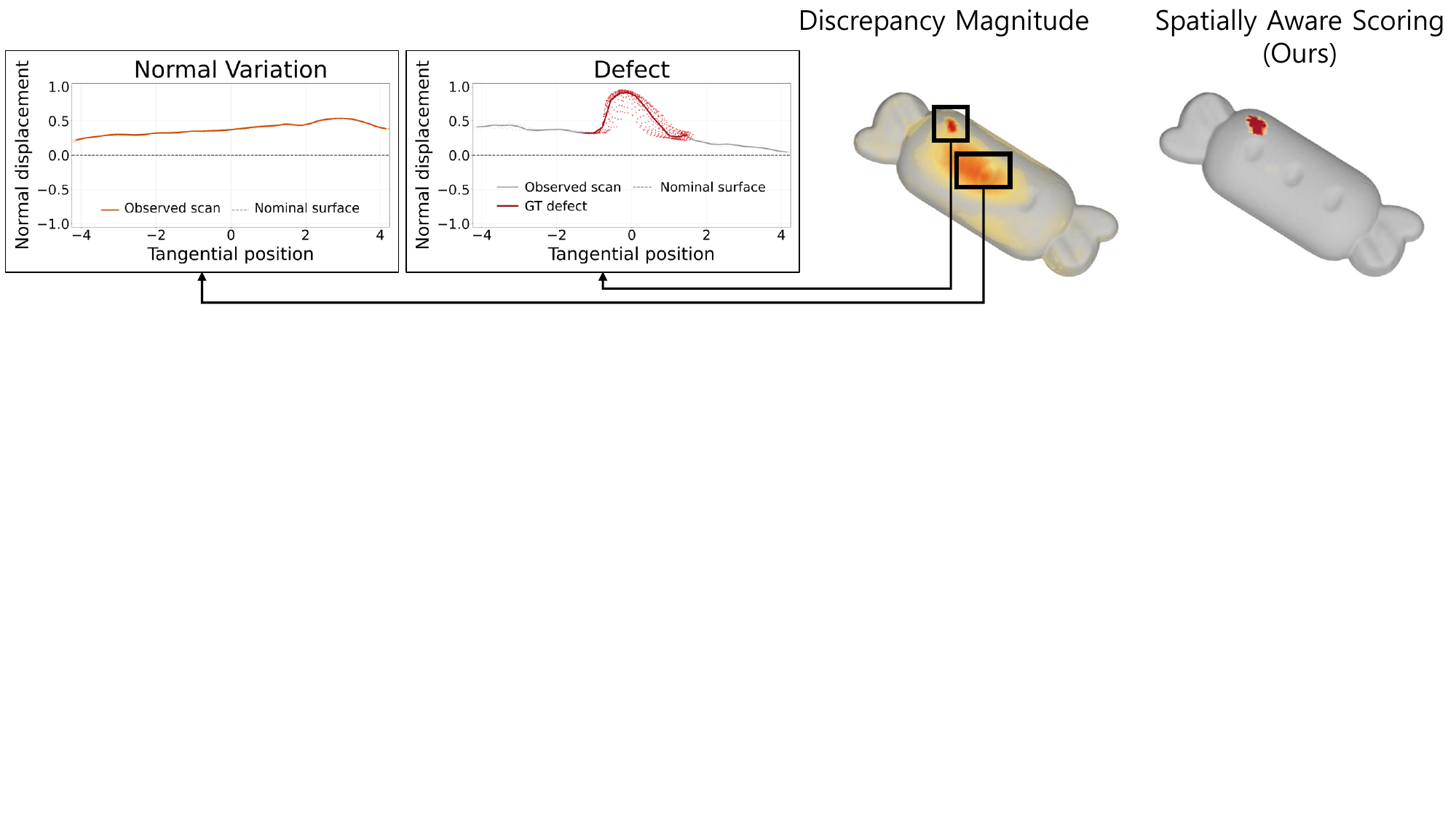}  
  \vspace{-2em}
  \caption{
    \textbf{Beyond discrepancy magnitude}. Two geometric deviations of similar magnitude can carry different evidence of a defect: the left-hand profiles from the boxed regions contrast a narrow bump (right) with broad, smooth normal variation (left). Our method interprets these spatial patterns relative to the variation observed in normal shapes, highlighting the anomalous region.
}
\vspace{-1em}
  \label{fig:teaser}
\end{figure}

As illustrated in Fig.~\ref{fig:teaser}, a narrow bump and a broad, smooth variation can have similar deviation magnitudes yet carry different evidence of a defect.
In a setting where broad variations recur in normal scans, the localized bump is an unusual departure despite its comparable magnitude.
The interpretation also depends on the surrounding geometry and the patterns of variation permitted there.
\yj{Scoring rules driven by per-point deviation magnitude cannot make this distinction, and learned embeddings entangle it with appearance factors that are difficult to control.}
This motivates a central question: \emph{how can geometric discrepancies be represented together with their spatial extent, and assessed relative to the joint variation expected from normal shapes?}

We propose a unified framework that uses a nominal surface as the computational domain for this analysis.
For each category, a surface reconstructed from a normal reference scan provides a fixed geometric basis.
We align each query point cloud and lift its signed normal discrepancies into a scalar field on that surface.
\yj{Crucially, the query itself is never reconstructed or embedded: its measured points enter the analysis directly, and only the reference geometry is fixed.} We construct multiscale responses from a common variational formulation that balances fidelity to the observed discrepancy with Dirichlet regularization on the nominal surface. Varying the interaction length yields screened-Poisson equilibria that reveal spatial structure at different scales. Differences between these equilibria, together with the finest residual and the coarsest field, form an exactly additive representation of the discrepancy.

% We then probe the field through screened-Poisson equilibria, which balance fidelity to the discrepancy with coupling between neighboring surface locations.
% Increasing the interaction length reveals how the discrepancy is organized across spatial scales.
% Four equilibria define five additive response channels that jointly preserve the input field, from the finest reaction to the coarse equilibrium.
% % The representation follows a single
% \yj{Because every channel arises from the same}
% Dirichlet equilibrium principle
% % and gives
% \yj{at a different interaction length, the decomposition is not a hand-designed feature set:}
% each channel \yj{has} a defined \yj{variational} role
% % in describing the same geometric discrepancy.
% \yj{, and their sum recovers the input discrepancy exactly}.

To interpret these responses, we
% learn
\yj{estimate} their joint
% normal
distribution \yj{over normal scans,} conditioned on nominal surface geometry.
A conditional Gaussian defines a quadratic potential whose minimum is the expected normal response and whose \yj{precision determines how strongly departures are penalized}.
% The potential accounts for which combinations of scale responses commonly vary together in normal scans and assigns higher costs to departures along tightly constrained directions.
\yj{Its full covariance captures which scale responses vary together in normal scans, penalizing departures along tightly constrained directions.}
% We fit this potential through normal likelihood and score anomalies
\yj{The} potential \yj{is trained}
% using normal scans alone,
with no anomaly examples
% and no anomaly synthesis, and
\yj{or synthesis;} anomalies \yj{are scored}
by the energy gap from its normal reference state\yj{, which is zero at the expected response for every conditioning geometry}.
% This places the expected response at zero for each conditioning geometry while retaining the trained sensitivity to normal variation.
% One network is
\yj{A single} shared \yj{model serves all}
% across
categories within each dataset\yj{; only the}
% , with category-specific
nominal surface 
% and  response normalization
\yj{~is} category-specific.

Experiments on Real3D-AD and Anomaly-ShapeNet
% demonstrate strong object-level detection and point-level localization.
\yj{show that a single shared model surpasses not only unified baselines but also the strongest category-specific methods: point-level AUROC reaches 92.7\% and 97.2\%, exceeding the previous best by 4.9 and 3.6 points, and mean object-level AUROC is the highest among unified methods on both benchmarks.}
Controlled
% component
ablations
% examine the roles of scale
\yj{isolate the contributions of the multiscale}
responses \yj{ and}
% , nominal
geometry conditioning\yj{, with the largest gains on the noisy real-scan benchmark where spatial structure matters most}.
Our contributions are:
\begin{itemize}
    \item A nominal-surface formulation that
    % places
    \yj{analyzes} measured
    % geometric
    \yj{query} discrepancies \yj{directly} on a fixed \yj{reference} domain,
    \yj{avoiding query reconstruction and} making
    % their spatial interactions
    \yj{the spatial interaction of deviations} explicit
    % for anomaly analysis.
    \yj{and analyzable}.
    \item
    % A
    \yj{An exactly additive}
    % five-channel
    \yj{multiscale}
    equilibrium representation\yj{, derived from a single screened-Poisson operator,} that
    % preserves the discrepancy field while exposing
    \yj{exposes}
    % its
    \yj{the} spatial organization
    % through responses to a common surface operator at multiple scales.
    \yj{of a discrepancy across scales without discarding any of its amplitude}.
    \item A geometry-conditioned
    % response
    potential\yj{, shared across categories and trained on normal scans, whose} energy-gap \yj{scores achieve state-of-the-art point-level localization on Real3D-AD and Anomaly-ShapeNet while surpassing category-specific methods with one model}.
\end{itemize}

% ==================== BEGIN RW ====================

\section{Related Work}

\subsection{2D Anomaly Detection}

% Unsupervised 2D anomaly detection has been extensively studied, with existing approaches mainly categorized into feature embedding and reconstruction-based methods.
Feature embedding methods model normal feature distributions or construct representative memory banks for anomaly comparison
\citep{defard2021padim,roth2022patchcore,gudovskiy2022cflow},
while reconstruction-based approaches identify anomalies from discrepancies between inputs and reconstructed normal counterparts
\citep{zavrtanik2021draem,yao2024glad,zhang2024realnet,na2025fastadnet}.
Recent studies further extend anomaly detection to unified multi-category settings
\citep{you2022uniad,guo2025dinomaly,he2024mambaad,lee2026continual,kim2026ted,tae2026revealing}.
However, compared with regular image grids, point clouds are sparse and unordered and require explicit modeling of 3D geometric structure.

\subsection{3D Anomaly Detection}

Recent 3D anomaly detection methods
exploit handcrafted or pretrained geometric representations for point-cloud anomaly comparison \citep{bergmann2023deep3d,horwitz2023btf,wang2023m3dm,cao2024cpmf},
combine geometric alignment and learned point representations
\yj{into memory-based models} \citep{liu2023real3d,chu2023shapeguided,zhu2024group3ad,liang2025ismp},
\yj{or} detect anomalies from reconstruction errors or predicted geometric corrections
\citep{li2024imrnet,zhou2024r3d,ye2025po3ad}\yj{, alongside} zero-shot, unified\yj{,} and registration-aware formulations \citep{zhou2024pointad,cheng2025mc3d,kim2026sedir,yu2025registration}.
\yj{Recent methods incorporate geometric priors more explicitly:}
CASL exploits multi-scale curvature for representation learning \citep{zha2026casl}, AARD aligns diffusion reconstruction with surface normals \citep{wu2026aard}, and PASDF employs continuous geometric representations for localization and repair \citep{zheng2025pasdf}\yj{; all use geometry to shape a learned representation of the query}.
In contrast, we \yj{treat} the nominal surface as a computational domain for measured query-to-reference discrepancies\yj{, without learning a representation of the query itself: the multiscale structure we compute is that of the measured discrepancy, not of the shape.}
\yj{A} common surface equilibrium operator characterizes \yj{its} spatial organization across scales, while a shared geometry-conditioned potential evaluates \yj{its} joint departure from normal variation.

\subsection{Multiscale signal processing}
Multiscale signal analysis spans Laplacian pyramids
\citep{burt1987laplacian}, surface filtering
\citep{taubin1995signal,desbrun1999implicit}, and diffusion
and spectral graph wavelets
\citep{coifman2006diffusion,hammond2011wavelets}.
Building on these ideas, we construct an additive multiscale
representation of query-to-surface discrepancy fields
using screened-Poisson equilibria, and combine it with a shared
geometry-conditioned model of normal variation for 3D anomaly detection.

\begin{figure}[t]
  \centering

  \includegraphics[width=1.0\linewidth, trim={0 340 0 0mm},clip]{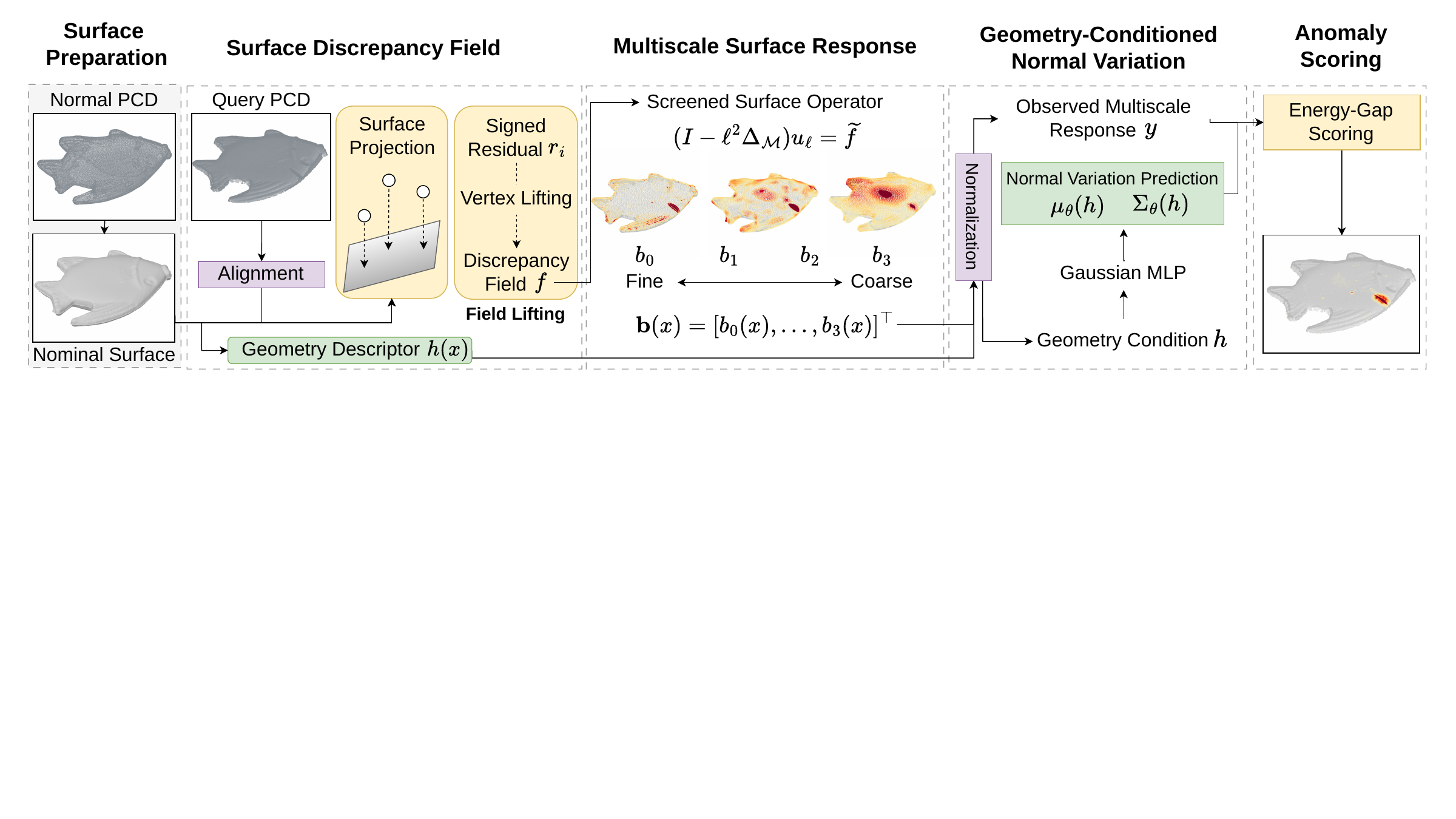}  
  
  \caption{
    \textbf{Overview of the proposed framework.}
    Query residuals are lifted into a nominal-surface
    discrepancy field and analyzed through multiscale
    equilibrium responses.
    A shared geometry-conditioned Gaussian model localizes
    anomalies via energy gaps from expected normal responses.
}
  \label{fig:Overview}
\end{figure}

\section{Methodology}
\label{sec:method_rewritten}

Our method (Fig.~\ref{fig:Overview}) evaluates both the spatial pattern of a geometric discrepancy and its consistency with normal shape variation.
We first express the differences between a scan and a nominal surface as a scalar field on that surface.
We then examine how this field changes under smoothing at several spatial scales,
% obtaining five response channels.
\yj{obtaining a multiscale set of response channels.}
Normal scans establish which combinations of these responses are expected at different surface geometries.
At inference, we score query responses by their departure from this learned normal reference.
Normal training scans and test queries follow the same field and response construction.

\subsection{Surface discrepancy representation}
\label{sec:rewrite_field}

\paragraph{A common domain for geometric differences.}
Analyzing the spatial pattern of a discrepancy requires a domain that
defines how nearby measurements are connected along the object surface.
For each category, we reconstruct a nominal triangular surface
$\mathcal M$ from one predetermined normal scan using pretrained
NKSR~\citep{huang2023nksr}. We rigidly align each input scan to this
reference using geometric initialization and robust ICP refinement\yj{~\citep{besl1992method}}.
Coordinates are normalized by the nominal bounding-box diagonal, and
each aligned scan retains its measured points\yj{; no resampling or reconstruction is applied to the scan itself}.
For a scan $Q=\{q_i\}_{i=1}^{N_Q}$ with $N_Q$ points, we measure its
signed displacement along the nominal surface normal:
\begin{equation}
 p_i=\Pi_{\mathcal M}(q_i),
 \qquad
 r_i=\bm n(p_i)^{\mathsf T}(q_i-p_i).
 \label{eq:rewrite_residual}
\end{equation}
Here $p_i$ is the closest surface point returned by the projection
$\Pi_{\mathcal M}$, and $\bm n(p_i)$ is the oriented unit normal of
its triangle. The scalar $r_i$ records the magnitude and sign of the
local normal displacement\yj{: positive where the scan lies outside the nominal surface and negative where it lies inside}.

\paragraph{From point measurements to a surface field.}
We
% transfer these measurements to surface vertices by robustly
% aggregating
\yj{lift these measurements to surface vertices by robust aggregation of}
nearby projected residuals with compatible normals,
% using weights that decrease
\yj{weighted by} distance\yj{; see Appendix~\ref{app:implementation_details} for details}.
% This lifting step produces
\yj{The resulting}
vertex values
% that
are linearly interpolated within each triangle,
defining a discrepancy field $f(x)$
% at surface location
\yj{for} $x\in\mathcal M$\yj{, with spatial relationships supplied by the nominal mesh}.
% The nominal mesh thus supplies the spatial relationships used to analyze
% the measured differences.
% To compute surface responses where observations are incomplete, we
\yj{Where observations are incomplete, we}
keep observed values fixed and fill unobserved regions
by minimizing squared surface gradients, yielding a harmonic extension
$\widetilde f$\yj{, restricted to connected components containing observations}.
% Computation is restricted to connected components
% containing observations.
We retain the
% original
observation mask for
% subsequent
learning and scoring\yj{, so extended values support the surface solves but are not treated as observations}.

\subsection{Multiscale surface responses}
\label{sec:rewrite_responses}

A narrow bump and a broad deformation can have the same maximum
discrepancy
% while occupying
\yj{but} different spatial extents. Smoothing over increasing distances
% changes these patterns differently. We use these
% changes to
\yj{separates them. The resulting changes}
describe the spatial structure of $\widetilde f$; normal
training data will determine which response patterns are expected.
\paragraph{Balancing fidelity and surface smoothness.}
At a spatial scale $\ell>0$, we seek a field $u$ that stays close to
$\widetilde f$ while varying smoothly along the surface. These two
requirements give the objective
\begin{equation}
 \begin{aligned}
 \mathcal J_\ell(u;\widetilde f)
 =\frac12\int_{\mathcal M}(u-\widetilde f)^2\,dA
   +\frac{\ell^2}{2}\int_{\mathcal M}
       \|\nabla_{\mathcal M}u\|_2^2\,dA, \qquad
 u_\ell=\arg\min_u\mathcal J_\ell(u;\widetilde f).
 \end{aligned}
 \label{eq:rewrite_smoothing}
\end{equation}
Here $dA$ is surface area and $\nabla_{\mathcal M}u$ is the tangential
gradient, which measures how $u$ changes along the surface. The first
term preserves the input values. The second, the Dirichlet energy~\yj{\citep{pinkall1993computing}},
penalizes rapid spatial variation. Increasing $\ell$ strengthens this
penalty and smooths the field over a broader range.
The minimizing field $u_\ell$ balances these two terms and is referred
to as the equilibrium response at scale $\ell$.
\yj{Here $\ell$ specifies an analysis length on the nominal surface rather than a physical material constant.}
The optimality condition
for this minimization gives the screened-Poisson equation~\yj{\citep{yukawa1935interaction,chuang2011interactive}}
% , given as:
\begin{equation}
 (I-\ell^2\Delta_{\mathcal M})u_\ell=\widetilde f,
 \label{eq:rewrite_screened}
\end{equation}
where $I$ is the identity and $\Delta_{\mathcal M}$ is the surface
Laplacian, defined as the divergence of the tangential gradient.
% We solve this equation on the nominal mesh. Each scale produces
% a separate response to the same input field.
We solve this equation on the nominal mesh\yj{, following implicit surface filtering~\citep{desbrun1999implicit}}. Each scale produces
a separate response to the same input field.

% \paragraph{Recording changes across scales.}
\paragraph{An additive multiscale decomposition.}
% We use four lengths $\ell_j=2^j h_0$, $j=0,1,2,3$, and write
\yj{With $J$ dyadic lengths $\ell_j=2^j h_0$, $j=0,\dots,J{-}1$, we write}
$u_j=u_{\ell_j}$. The base length $h_0$ is determined from the
nominal mesh spacing and source sampling resolution and remains fixed
for all scans of that category. To record the changes introduced by
smoothing, we construct
\begin{equation}
 \begin{aligned}
 b_0&=\widetilde f-u_0,\qquad
 % b_4=u_3,\\
 \yj{b_J=u_{J-1},}\\
 b_j&=u_{j-1}-u_j,\qquad
 % j=1,2,3,\\
 \yj{j=1,\dots,J{-}1,}\\
 \bm b(x)&=
 % [b_0(x),b_1(x),b_2(x),b_3(x),b_4(x)]^{\mathsf T}.
 \yj{[b_0(x),\dots,b_J(x)]^{\mathsf T}.}
 \end{aligned}
 \label{eq:rewrite_bands}
\end{equation}
The first channel records the difference introduced by the finest
smoothing. The
% three
intermediate channels record additional changes
as the smoothing length increases, and the final channel retains the
coarsest field. Adding these channels cancels the intermediate fields,
giving
% $\sum_{j=0}^{4}b_j(x)=\widetilde f(x)$.
\yj{$\sum_{j=0}^{J}b_j(x)=\widetilde f(x)$.}
Thus, the
% five-dimensional
\yj{$(J{+}1)$-dimensional}
response retains the input field value
while describing how it separates across spatial scales.
\yj{The decomposition is exactly additive for any $J$: no component of the input discrepancy is discarded.}
This allows
discrepancies of similar amplitude to have distinct response patterns.
\yj{We use $J=3$, giving four response channels, and examine this choice in Table~\ref{tab:band_count_ablation}}.

\begin{figure*}[t]
  \centering

  \begin{subfigure}[t]{0.32\textwidth}
    \centering
    \includegraphics[width=\linewidth]{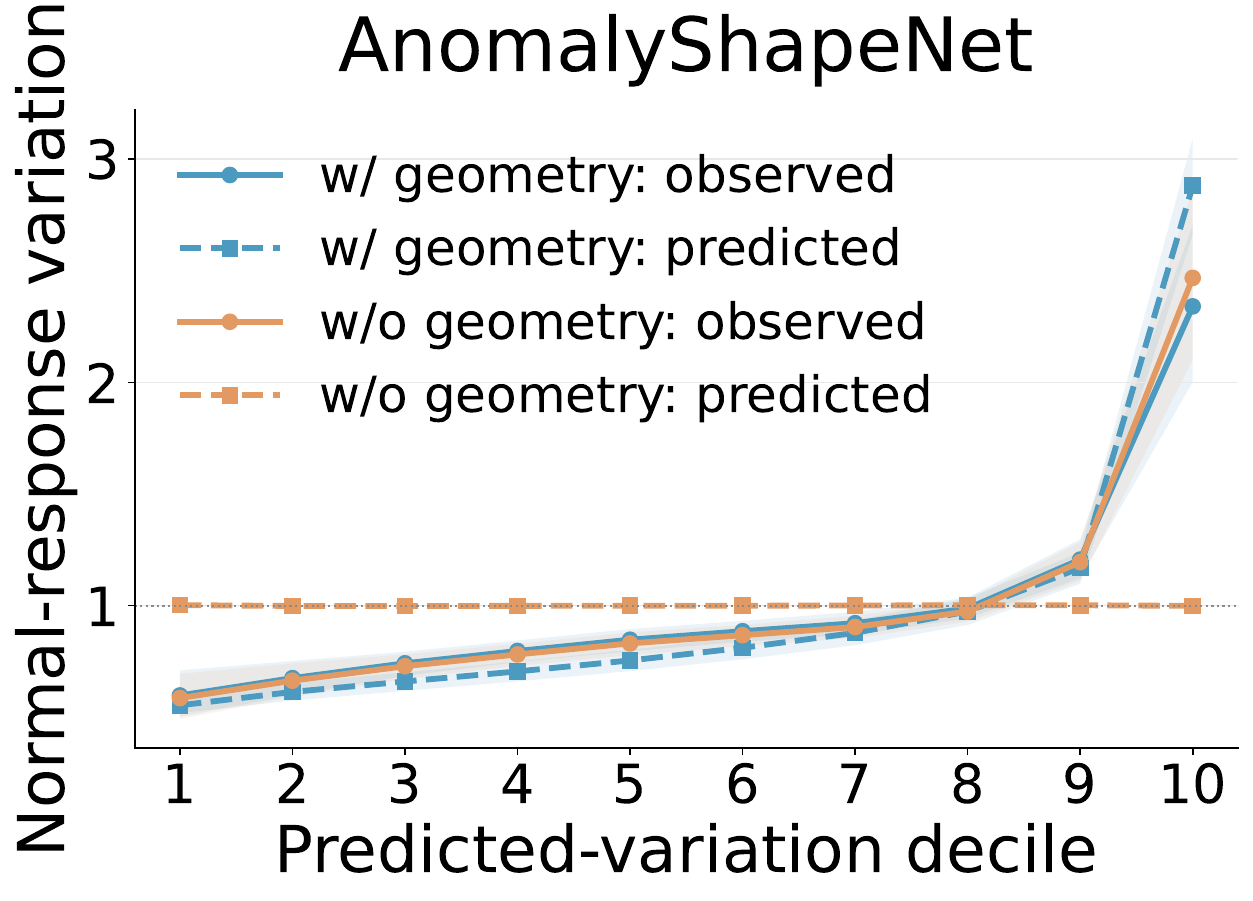}
    \caption{Normal-variation tracking on Anomaly-ShapeNet}
    \label{fig:variation_tracking_asn}
  \end{subfigure}
  \hfill 
  \begin{subfigure}[t]{0.32\textwidth}
    \centering
    \includegraphics[width=\linewidth]{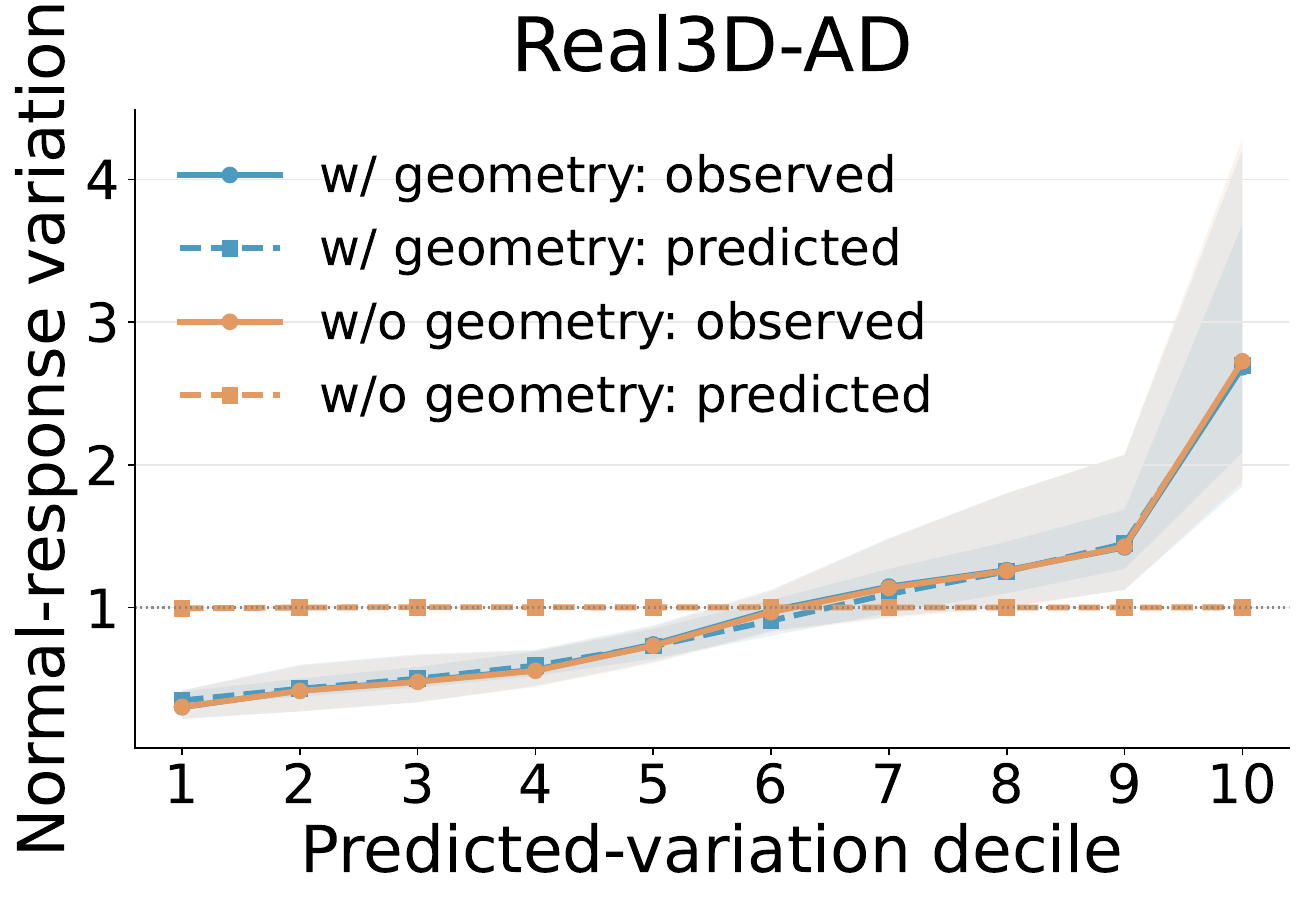}
    \caption{Normal-variation tracking on Real3D-AD}
    \label{fig:variation_tracking_real3d-ad}
  \end{subfigure}
  \hfill
  \begin{subfigure}[t]{0.32\textwidth}
    \centering

    \includegraphics[width=\linewidth]{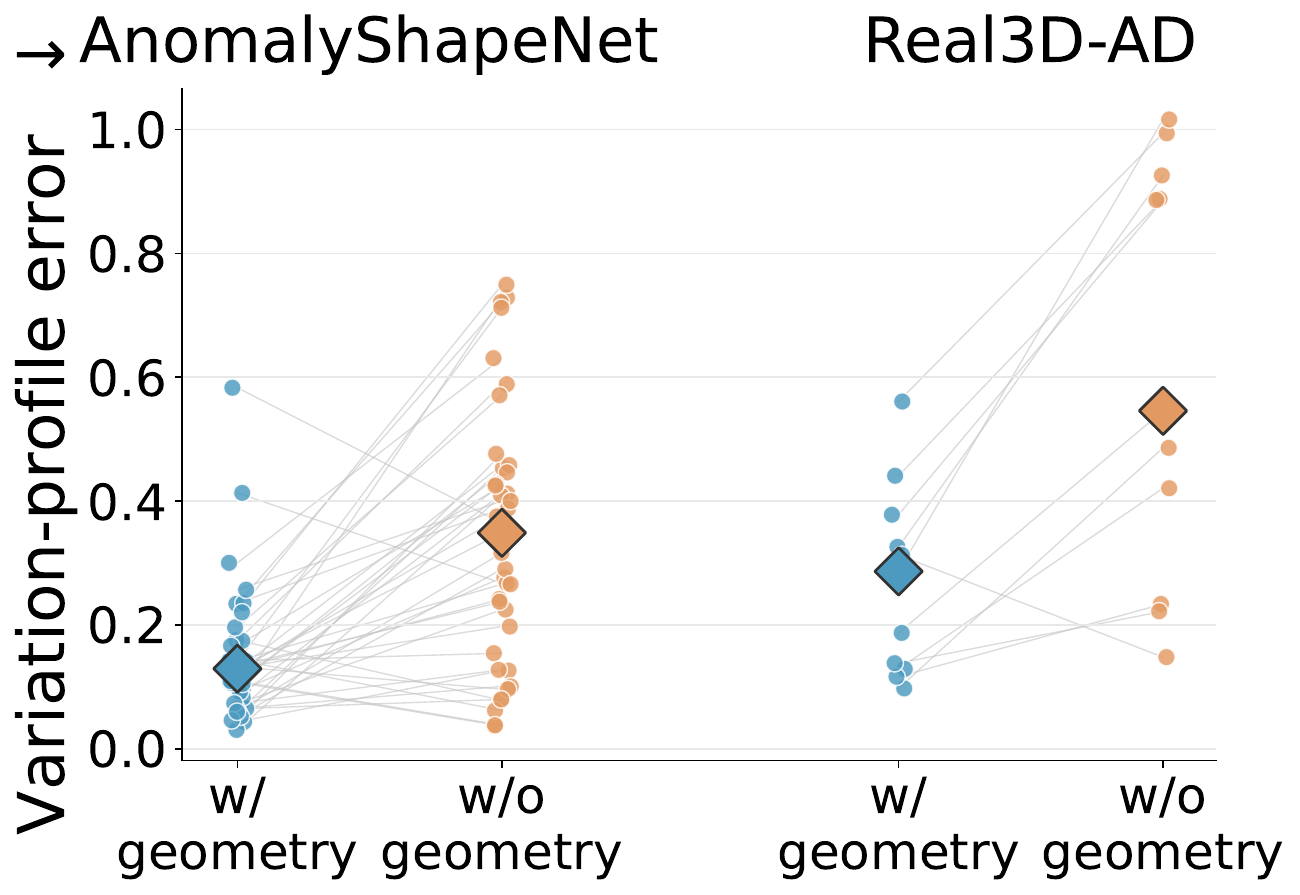}
    \caption{Category-wise profile error} % (c)에 맞는 캡션 및 라벨로 수정
    \label{fig:variation_category_error}
  \end{subfigure}

\caption{
\textbf{Geometry conditioning captures relative variation in normal responses.}
(a,b) Held-out normal locations\yj{,} grouped into deciles of the
\yj{conditioned}
model's predicted total variance\yj{; the same groups are used with and without conditioning}.
\yj{Solid: observed squared deviations from each model's predicted mean; dashed: predicted variances, each normalized by its overall mean. The conditioned model rises with the observed variation\yj{;} the unconditioned one cannot.}
(c)
\yj{Per-category error}
between predicted and observed variation profiles\yj{, lower with conditioning on both datasets}.
}
\label{fig:geometry_variation}
\end{figure*}

\subsection{Learning geometry-conditioned normal variation}
\label{sec:normal_model}

Normal scans also yield nonzero responses because of ordinary shape
variation and measurement differences.
% Moreover, the
\yj{The} same response can
% have different significance
\yj{carry different evidence} in different geometric contexts.
We therefore learn a normal reference for the joint responses,
conditioned on the nominal
% surface
geometry.

\paragraph{Geometry as a shared conditioning variable.}
At each location, a fixed descriptor $\bm h(x)\in\mathbb R^{2}$
summarizes normal variation and relative departure from the local
tangent plane.
% at two neighborhood sizes.
\yj{Both statistics are computed over a single neighborhood size $K$; see Appendix~\ref{app:implementation_details} for details.} Normal variation measures changes in surface orientation, while
the normal-height ratio measures out-of-plane displacement relative
to the neighborhood's spatial extent.
For example, nearly planar
and curved regions provide different contexts
for a measured discrepancy. Conditioning on nominal geometry allows
the model to share information across locations and categories with
similar geometric contexts.

% \paragraph{Conditioning on the nominal geometry.}
% The expected variation can depend on the surrounding surface shape.
% For example, a locally flat region and a region near a boundary provide
% different geometric contexts for a measured discrepancy. We describe
% this context with a fixed nominal descriptor
% $\bm h(x)\in\mathbb R^{10}$, summarizing local shape, variation in
% surface normals, and boundary structure at two neighborhood sizes.
\paragraph{A conditional model of normal responses.}
A shared network with parameters $\theta$ predicts the mean response
% $\bm\mu_\theta(\bm h)\in\mathbb R^5$ and a full positive-definite
% covariance $\Sigma_\theta(\bm h)\in\mathbb R^{5\times5}$.
\yj{$\bm\mu_\theta(\bm h)\in\mathbb R^{J+1}$ and a full positive-definite
covariance $\Sigma_\theta(\bm h)\in\mathbb R^{(J+1)\times(J+1)}$.}
We model the normal response with the conditional Gaussian density
\begin{equation}
 p_\theta(\bm b\mid\bm h)
 =\mathcal N\!\left(
    \bm b;\bm\mu_\theta(\bm h),\Sigma_\theta(\bm h)\right).
 \label{eq:rewrite_gaussian}
\end{equation}
The mean specifies the expected response, while the covariance describes normal variability and cross-channel relationships, such as two channels typically increasing together.
Conditioning on the fixed nominal
descriptor gives all queries the same normal reference at a given
surface location.

\paragraph{Fitting the normal distribution.}
\gj{We train one network across categories within each dataset.
Response and geometry-descriptor normalization use statistics
estimated from normal training scans pooled across all categories
and fixed at inference; see Appendix~\ref{app:implementation_details} for details.}
% We train one network across categories within each dataset, with
% category-specific nominal surfaces and \gj{global response normalization} fitted
% from normal training scans\yj{, see Appendix for more detailed description}.
Below, the predicted mean and covariance
are expressed in the
% five-channel
\yj{band}
coordinates $\bm b$.
Let $\mathcal D_{\mathrm N}$ denote the normal training response--geometry
pairs and let $\bm\delta_\theta=
\bm b-\bm\mu_\theta(\bm h)$ be the departure from the predicted mean.
Minimizing the Gaussian negative log likelihood gives, up to constants
independent of $\theta$,
\begin{equation}
 \mathcal L(\theta)
 =\mathbb E_{(\bm b,\bm h)\sim\mathcal D_{\mathrm N}}
 \left[
  \frac12\bm\delta_\theta^{\mathsf T}
    \Sigma_\theta(\bm h)^{-1}\bm\delta_\theta
  +\frac12\log\det\Sigma_\theta(\bm h)
 \right].
 \label{eq:rewrite_nll}
\end{equation}
% The quadratic term penalizes deviations relative to the predicted
% normal variability. The log-determinant term penalizes overly broad
% distributions; together they fit the expected responses and their
% spread.
\yj{The two terms act in opposition on the covariance: the quadratic term alone could be reduced by inflating $\Sigma_\theta$, flattening the model, and the log-determinant term penalizes exactly this inflation.}
At their balance, the model estimates the descriptor-conditional mean and covariance of normal responses, capturing their expected values and variability at each geometric context.
Training gives categories and scans equal weight and uses
surface-area weighting within each scan. Surface operators and
response construction remain fixed while the network learns the normal
distribution. Model selection uses held-out normal scans.
\yj{Figure~\ref{fig:geometry_variation} supports this on held-out normal data: locations are grouped into deciles of the conditioned model's predicted variance, both models are evaluated on the same groups, and category-wise profiles are compared by bin-mass-weighted absolute log error. Conditioning captures variation across these groups and reduces profile error on both datasets.}

\subsection{Normal-referenced anomaly scoring}
\label{sec:rewrite_scoring}

\paragraph{A potential relative to the normal reference.}
The equilibrium operators describe how discrepancies are spatially
organized, and the learned distribution determines which joint
responses are expected at a given nominal geometry. To evaluate a
query, we use the Gaussian negative log density as a response-space
potential:
\begin{equation}
 \Phi_\theta(\bm y;\bm h)
 =-\log p_\theta(\bm y\mid\bm h).
 \label{eq:rewrite_energy}
\end{equation}
For fixed $\bm h$, this potential is minimized at $\bm\mu_\theta(\bm h)$. Its minimum
% value
depends on the covariance through the Gaussian's peak density.
% Our scoring objective is to
\yj{To}
measure departure relative to each geometry's normal reference,
% so
we subtract this minimum and retain the
% increase in potential
\yj{potential increase} caused by the observed response.
\yj{Next, a}t each valid projected query point $p_i$, we
% first barycentrically
interpolate the raw band responses and nominal descriptors
\yj{linearly from the vertices of the projected triangle}, then
apply the fixed training normalizations and evaluate the network.
Let $\bm y_i$ and $\bm h_i$ be the resulting standardized quantities,
and let $\bm\delta_i=\bm y_i-\bm\mu_\theta(\bm h_i)$. The point score is
\begin{equation}
 \begin{aligned}
 s_i
 =\Phi_\theta(\bm y_i;\bm h_i)
   -\Phi_\theta(\bm\mu_\theta(\bm h_i);\bm h_i)
 =\log\frac{
      p_\theta(\bm\mu_\theta(\bm h_i)\mid\bm h_i)}{
      p_\theta(\bm y_i\mid\bm h_i)}
 =\frac12\bm\delta_i^{\mathsf T}
      \Sigma_\theta(\bm h_i)^{-1}\bm\delta_i.
 \end{aligned}
 \label{eq:rewrite_gap}
\end{equation}
The Gaussian normalization terms cancel because both potentials use
the same conditioning geometry.
\yj{We call this score the energy gap, following the convention $p\propto\exp(-E)$~\citep{lecun2006tutorial}.}
%statistically, it is half the squared Mahalanobis distance under the geometry-conditioned normal model. The ratio form gives its direct reading: $s_i$ measures how much less probable the observed response is than the most probable normal one at the same geometry.}
The dimensionless score is zero at the predicted normal mean and increases most along directions with little normal variation. Cross-coordinate correlations determine whether the observed combination follows the learned normal relationships.
% Thus, the gap removes the geometry-dependent baseline while preserving sensitivity to the covariance.
\gj{The fixed invertible affine transformation between $\mathbf y$
and $\mathbf b$ (Appendix~\ref{app:implementation_details}), together with the corresponding
transformations of the mean and covariance, leaves this quadratic
energy gap unchanged.}
% \paragraph{Point and object predictions.}
% The scores $s_i$ provide point-level anomaly predictions, and the
% object score is the mean of the highest-scoring $1\%$ of these
% point scores. This aggregation retains localized evidence while
% reducing dependence on a single extreme point. The appendix
% specifies the lifting procedure, spatial-resolution estimates,
% descriptor construction, covariance parameterization, normalization,
% and equivalent response-coordinate transformations.
\yj{The scores $s_i$ serve directly as point-level predictions; the object score is the mean of the highest-scoring $1\%$, retaining localized evidence without depending on a single extreme point.}
%The appendix specifies the lifting, spatial-resolution, descriptor, covariance, normalization, and response-coordinate details.}

%\paragraph{Point and object predictions.}
%The scores $s_i$ provide point-level anomaly predictions, and the
%object score is the mean of the highest-scoring $1\%$ of these
%point scores. This aggregation retains localized evidence while
%reducing dependence on a single extreme point. The appendix
%specifies the lifting procedure, spatial-resolution estimates,
%descriptor construction, covariance parameterization, normalization,
%and equivalent response-coordinate transformations.

% ==================== BEGIN Experiments ====================

\section{Experiments}

\subsection{Experimental Setup}
\label{subsec:experimental_setup}

We evaluate
% our method
on two
% 3D anomaly detection
benchmarks\yj{:} Real3D-AD~\citep{liu2023real3d}
% and Anomaly-ShapeNet~\citep{li2024imrnet}.
% Real3D-AD consists of
\yj{, with} high-resolution real-world scans from 12 categories \yj{and} 100 test samples per category\yj{, and the synthetic}
Anomaly-ShapeNet
% is a synthetic benchmark with
\yj{~\citep{li2024imrnet}, with 1,600 samples across 40 categories; all baseline methods compared below, published since 2024, evaluate on these two benchmarks.}
Both
% datasets
provide four complete ($360^\circ$) normal point clouds per category for training\yj{, while} Real3D-AD provides single-view test scans, introducing partial observations at inference. \yj{Here, we use only these normal training samples.}

\paragraph{Evaluation Metrics.}
We
% evaluate performance using the area under the receiver operating characteristic curve (AUROC).
% We report
\yj{report the area under the receiver operating characteristic curve at the} object
% -level AUROC (O-AUROC) for
\yj{level, O-AUROC, for} detecting anomalous objects, and
% point-level AUROC (P-AUROC)
\yj{at the point level, P-AUROC,} for localizing anomalous regions.
Both are
\yj{reported per category and as the mean (\%; higher is better).}
% All scores are expressed as percentages, with higher values indicating better performance.

\paragraph{Baseline Methods.}
We compare
% our method
against \yj{prior approaches}
% , including
\yj{:}
PatchCore(FPFH)~\citep{roth2022patchcore}, M3DM~\citep{wang2023m3dm}, Reg3D-AD~\citep{liu2023real3d}, IMRNet~\citep{li2024imrnet}, R3D-AD~\citep{zhou2024r3d}, ISMP~\citep{liang2025ismp}, PO3AD~\citep{ye2025po3ad},
PASDF~\citep{zheng2025pasdf}, Reg2Inv~\citep{yu2025registration}, 
PA3AD~\citep{ning2026pa3dd}, 
AF3AD~\citep{balapour2026af3ad}, 
and AARD~\citep{wu2026aard}, which train per-category models,
and the unified MC3D-AD~\citep{cheng2025mc3d}
and SeDiR~\citep{kim2026sedir}, which, like ours, learn one model
across categories within each dataset, with category labels used
for supervised losses in SeDiR but for reference selection in MC3D-AD and ours.
% and the unified MC3D-AD~\citep{cheng2025mc3d} and SeDiR~\citep{kim2026sedir}, which learn a single model across categories.
The results
are obtained from publicly available sources.

\input{tables/real3d_pauroc}

\input{tables/ASN_pauroc}

\subsection{Experimental Results}

\paragraph{Point-level results on Real3D-AD.}
In Table~\ref{tab:real3dad_p_auroc}, our method
achieves the highest mean P-AUROC of 92.7\% among all
compared methods.
It exceeds Reg2Inv
% ~\cite{wu2026aard}
, the strongest category-specific baseline,
by 4.9 percentage points and SeDiR
% ~\cite{kim2026sedir}
, the strongest unified
baseline, by 12.1 percentage points.
Importantly, these gains are obtained using a single
geometry-conditioned response potential shared across
categories, rather than separately trained
category-specific detectors.
% This supports nominal-surface discrepancy analysis for fine-grained anomaly localization in the unified setting.

\paragraph{Point-level results on Anomaly-ShapeNet.}
As shown in Table~\ref{tab:anomaly_shapenet}, our method achieves a mean P-AUROC of 97.2\%, surpassing
the strongest category-specific baseline, AARD, by
3.6 percentage points and the strongest unified baseline,
SeDiR, by 16.2 percentage points.
Together with the real-scan results, these gains over both baseline groups demonstrate the localization advantage of the multiscale surface equilibrium framework across real-world scans and synthetic shapes.

\paragraph{Object-level results.}
Our method achieves mean O-AUROCs of 84.1\% on Real3D-AD
and 94.8\% on Anomaly-ShapeNet (Tables~\ref{tab:real3dad_o_auroc} and~\ref{tab:anomaly_shapenet_o_auroc}), leading
unified methods on both benchmarks.
It ranks second overall on Real3D-AD, 1.1 percentage points
behind AF3AD, and first on Anomaly-ShapeNet, 1.5 points
above PA3AD and SeDiR.
Compared with category-specific methods published in 2026,
including AF3AD and PA3AD, our shared model leads in three
of the four benchmark--metric combinations.
For Shell, high-scoring normal regions concentrate near repeated ridge endings and the outer boundary.
Appendix~\ref{app:shell_analysis} examines this pattern.

\input{tables/real3d_oauroc}

\input{tables/ASN_oauroc}

\input{tables/components_plus_seed}

\begin{figure*}[t]
  \centering

  \begin{subfigure}[t]{0.32\textwidth}
    \centering
    \includegraphics[width=\linewidth]{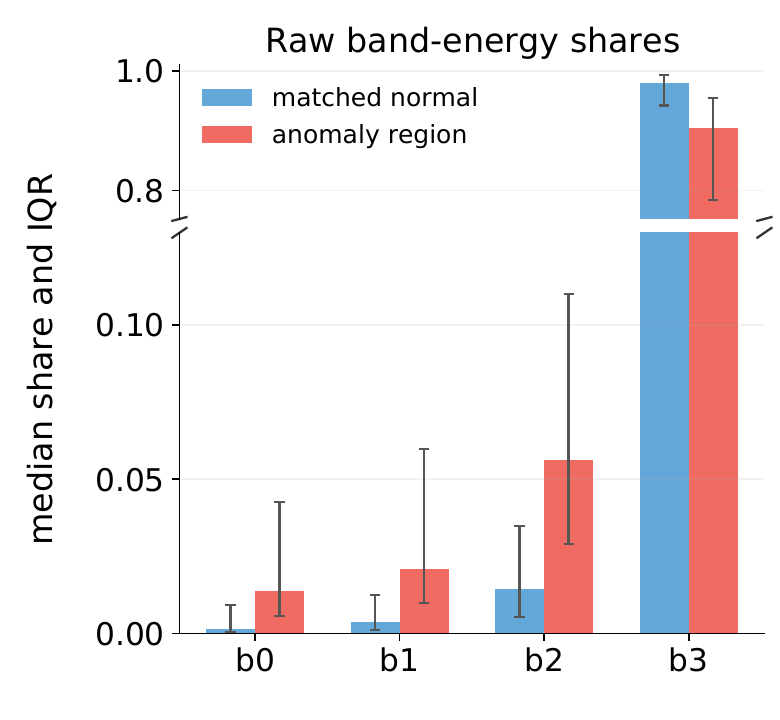}
    \vspace{-15pt}
    \caption{Raw band-energy shares.}
    \label{fig:raw_response_profile}
  \end{subfigure}
  \hfill % <- 첫 번째와 두 번째 사이 여백
  \begin{subfigure}[t]{0.32\textwidth}
    \centering
    \includegraphics[width=\linewidth]{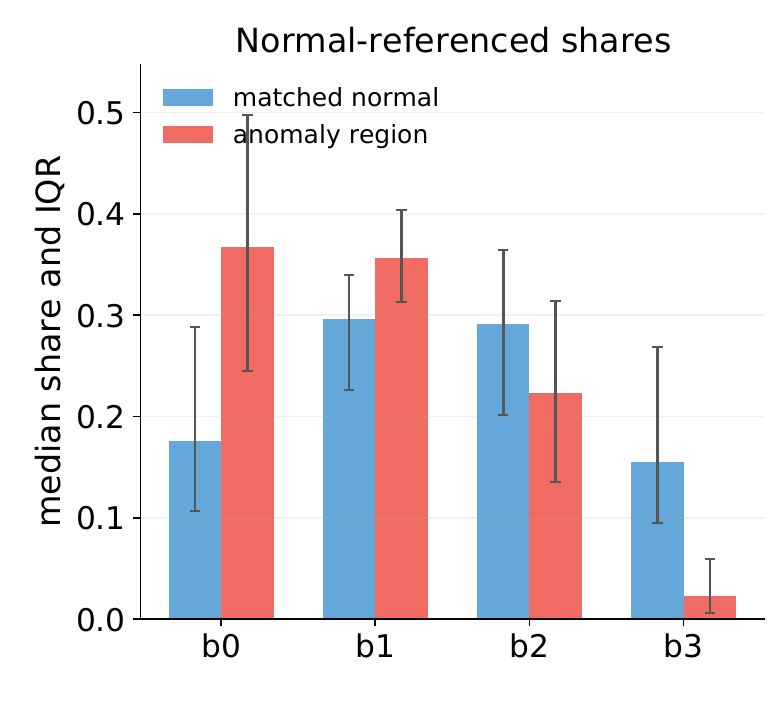}
    \vspace{-15pt}
    \caption{Normal-referenced shares.}
    \label{fig:normal_referenced_response}
  \end{subfigure}
  \hfill % <- 두 번째와 세 번째 사이 여백 (필수!)
  \begin{subfigure}[t]{0.32\textwidth}
    \centering

    \includegraphics[width=\linewidth]{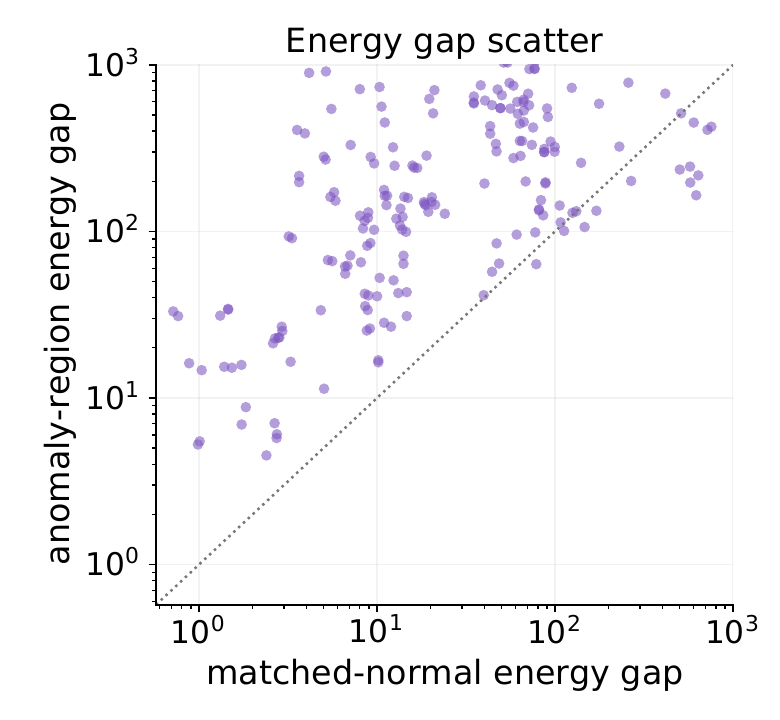}
    \vspace{-15pt}
    \caption{Energy gap scatter.} % (c)에 맞는 캡션 및 라벨로 수정
    \label{fig:energy_gap_scatter}
  \end{subfigure}

  \caption{
    \textbf{Similar deviation magnitudes, different spatial patterns.}
    \yj{Normal--anomaly} region pairs on Real3D-AD,
    matched by category, \yj{deviation} magnitude and sign, local geometry,
    and
    % observation
    support.
    \yj{Bands} range from fine\yj{, $b_0$,} to coarse\yj{, $b_3$}.
    (a) Median
    % raw
    band-energy shares \yj{with interquartile ranges: normal regions concentrate in $b_3$, anomalies shift toward finer bands.}
    (b) \yj{The same} shares after centering and scaling \yj{by the geometry-conditioned normal statistics, sharpening the contrast.}
    (c) Energy gaps of
    % the
    paired regions\yj{; points} above the identity line \yj{score the anomaly higher}.
  }
  \label{fig:matched_response_profiles}
\end{figure*}

\subsection{Ablation and Diagnostic Analysis}

\paragraph{Ablation studies.}
In Table~\ref{tab:ablation_components}, removing equilibrium responses reduces P-AUROC by 12.5 points on Real3D-AD and 3.6 on Anomaly-ShapeNet, highlighting the importance of multiscale spatial information for localization.
O-AUROC decreases by 11.8 and 1.1 points, respectively.
Removing geometry conditioning most affects object-level detection, lowering O-AUROC by 7.5 and 1.9 points and P-AUROC by 1.3 and 0.3 points.
This supports adapting normal-response distributions to local nominal geometry.
Restricting covariance to a diagonal matrix also reduces both metrics on both benchmarks, supporting correlation modeling beyond per-coordinate variances.
We also examine sensitivity to the number of scales
(Table~\ref{tab:band_count_ablation}).
We fix $J=3$ to retain two intermediate differences between
the fine residual and coarsest field.
Varying $J$ changes P-AUROC by only 0.7/0.4 pp on Real3D-AD/ASN.
Table~\ref{tab:five_band} shows that joint
multiscale modeling outperforms every single-band variant in both detection and localization on both benchmarks.
The larger Real3D-AD gains are consistent with the importance of spatially informed, geometry-conditioned scoring for partial real-world scans.
Top-1\% aggregation was fixed in advance.
Reducing the pooling fraction to 0.5\% changes O-AUROC by only 0.13 pp on Real3D-AD and 0.10 pp on ASN
(Table~\ref{tab:aggregation_sensitivity}).

\paragraph{Analysis of equilibrium responses.}
We examine whether multiscale responses distinguish
% geometric
discrepancies of comparable magnitude, using matched normal--anomaly region pairs on Real3D-AD: pairs share
% the
category, residual sign, and local geometry, with
% a
support-fraction
% difference
\yj{differences} below $0.05$ and top-$5\%$ residual magnitudes within a factor of $1.25$,
\yj{using} neither localization metrics nor energy-gap scores.
Figure~\ref{fig:raw_response_profile} shows normal regions are \yj{dominated by} the coarse \yj{band} $b_3$ \yj{and} anomalous regions shift toward finer \yj{bands}, a contrast sharpened by
geometry-conditioned normalization (Figs.~\ref{fig:normal_referenced_response},
\ref{fig:energy_gap_scatter}).
Across $221$ pairs, the median residual-magnitude ratio is $1.047$, yet the median energy-gap ratio is $8.23$, and the \yj{anomaly} scores higher in $92.8\%$ of cases,
compared with 60.6\% for a magnitude-only rule: pairs indistinguishable by magnitude are separated by their multiscale organization.
\yj{This holds} even when magnitude points the wrong way: among $87$ pairs where the normal region's residual is larger,
the anomaly still attains the higher energy gap in $79$ cases
% ($90.8\%$, median ratio $6.83$)
\yj{, $90.8\%$, with median ratio $6.83$}.
\gj{These matched-pair results support Fig.~\ref{fig:teaser}: spatial organization provides discriminative evidence beyond residual magnitude.}

\paragraph{Geometry conditioning.}
We further test whether the two descriptors separate regions with similar
geometry (Table~\ref{tab:vh_matched_pairs}). For pairs of normal regions with similar mean
descriptors ($d_h \le 0.5$; Appendix~\ref{app:strict_matched_pairs}), we compare the held-out NLL of each region under its own predicted covariance and under its partner's.
The own covariance is preferred in 81.8\% of the comparisons on Real3D-AD and
76.9\% on Anomaly-ShapeNet, against 50\% without conditioning, and still in
77.1\% and 74.2\% when the estimated normal variation of the two regions differs
by at least a factor of two.
% Locations with identical descriptors, however,
% receive the same predicted distribution.

\paragraph{Cross-dataset generalization.}
Because the model is conditioned on local geometry rather than category
identity, it can be applied to unseen categories (Table~\ref{tab:cross_dataset}). Each target category supplies one normal scan for its nominal surface and
descriptors, and the source model is not retrained. From Real3D-AD to Anomaly-ShapeNet, it reaches 94.4/97.1 O/P-AUROC, within
0.4/0.1 points of the target-trained model. Conversely, P-AUROC decreases by 2.0 and O-AUROC by 9.8 points. Localization transfers in both directions,
whereas object-level detection transfers well only from real to synthetic scans.

\paragraph{Alternative representations.}
Table~\ref{tab:alternative_representations} replaces the equilibrium responses with other representations under the same conditioning, scorer architecture, and training protocol. The screened-Poisson (SP) bands achieve the highest O- and P-AUROC among all representations on both benchmarks. All multiscale variants improve P-AUROC over the residual alone
(87.3--90.1\% vs.\ 80.2\% on Real3D-AD), supporting the premise that the
spatial organization of a discrepancy is informative, and the SP bands exceed
the best of them by 2.6 and 0.3 points. They also outperform the invertibly
related smoothing stack, which indicates better coordinates for fitting, not
more information. The gradient baseline comes close in
O-AUROC but is lower in P-AUROC by 7.7 and 1.5 points.

\paragraph{Representativeness of matched pairs.}
The 221 pairs cover 221 of 602 anomalous scans across nine of twelve
Real3D-AD categories, with no category contributing more than 16.74\%.
Varying one matching threshold at a time yields 168--293 pairs
(Table~\ref{tab:matching_threshold_sensitivity}).
Across these settings, the energy gap ranks the anomalous region higher
in 91.7--93.2\% of pairs, versus 58.9--62.5\% for magnitude-only scoring,
maintaining a margin above 30 percentage points.

% \paragraph{Registration sensitivity and limitations.}
% Alignment errors enter the measured discrepancy directly. With a rigid error
% injected after alignment (Table~\ref{tab:pose_perturbation}), a rotation of $0.25^\circ$ or a
% translation of $0.1\%\,D$ changes P-AUROC by at most 0.13 points, whereas $2^\circ$ or $1\%\,D$ reduces it by 5.1--12.0 points. Large initial pose errors
% are mostly corrected (Table~\ref{tab:pose_recovery}): for rotations up to $90^\circ$ and
% translations up to $10\%\,D$, the registration meets the recovery criterion in 97.8\% and 94.7\% of the trials on Real3D-AD and Anomaly-ShapeNet, respectively.
% Among recovered trials, median residual errors are below $10^{-3}$
% degrees and $10^{-7}\%D$ on both benchmarks. On Real3D-AD, 15 of the 16 unrecovered trials occur in Shell, which is also the main failure case
% (Appendix~\ref{app:shell_analysis}).

\input{tables/revision_sub1}

\section{Conclusion}
We presented a unified framework that directly analyzes measured query-to-surface discrepancies on a nominal surface without query reconstruction.
Screened-Poisson equilibria yield an exactly additive multiscale decomposition, preserving the discrepancy and exposing its spatial organization.
A geometry-conditioned Gaussian potential trained on normal scans and shared across categories scores joint departures through energy gaps.
On both benchmarks, one model per dataset achieves the highest
mean P-AUROC overall and O-AUROC among unified methods, while matched normal--anomaly pairs of near-identical magnitude exhibit an 8.23-fold median energy-gap ratio.
These results support interpreting geometric deviations not by magnitude alone, but by their spatial organization relative to expected normal variation.

%\clearpage

% ===================== END =====================

\subsection*{AI use statement}

In this work, we used generative AI tools for polishing the English text, grammar correction, and improving readability. We have not used generative AI tools for generating core research ideas, deriving mathematical proofs, synthesizing primary literature, or formulating novel scientific claims, and generating experimental data with AI is not applicable to this work. Additionally, we used generative AI tools for formatting LaTeX tables and generating boilerplate code for data visualization. We have reviewed all AI-assisted work. Specifically, all AI-assisted text revisions were meticulously cross-checked by the authors to ensure scientific accuracy and preserve the original meaning. Furthermore, any AI-generated code snippets were thoroughly verified, executed, and tested for correctness by the authors. We take responsibility for the final content of this work, including text, claims or artifacts produced with the aid of generative AI.

\subsection*{Ethics statement}

This work studies 3D anomaly detection for object inspection using the publicly available Real3D-AD and Anomaly-ShapeNet benchmarks. The study does not involve human participants or the collection of personal data.

\subsection*{Reproducibility statement}

Section~\ref{sec:method_rewritten} describes the proposed framework, including surface discrepancy construction, multiscale equilibrium responses, geometry-conditioned normal-response modeling, and anomaly scoring. Section~\ref{subsec:experimental_setup} specifies the benchmarks, training data, and evaluation metrics. Appendix~\ref{app:implementation_details} provides implementation details for the model architecture, surface preparation and field lifting, discrete operators and spatial scales, geometry descriptors, and response normalization. It also specifies the optimization settings, random seed, model selection using held-out normal scans, and inference procedure. Appendix~\ref{app:diagnostic_protocols} describes the component-ablation settings and the diagnostic protocols for matched-pair response analysis and normal-variation tracking.

\section*{Acknowledgement}
This work was supported by the Institute of Information
\& Communications Technology Planning \& Evaluation (IITP)
grant funded by the Korea government (MSIT)
[RS-2021-II211341, Artificial Intelligence Graduate School
Program (Chung-Ang University), and RS-2022-II220124,
Development of Artificial Intelligence Technology for
Self-Improving Competency-Aware Learning Capabilities].

\bibliography{iclr2027_conference}
\bibliographystyle{iclr2027_conference}

\clearpage
\appendix
% ==================== BEGIN APPENDIX ====================
\setcounter{equation}{0}
\renewcommand{\theequation}{\arabic{equation}}

\section{Methodological Details}
\label{app:implementation_details}

\subsection{Implementation Details}

\paragraph{Model setup.}
The geometry-conditioned response predictor is an MLP with a $2$-dimensional geometry
input, two hidden layers of width $64$ with SiLU activations, and a
$14$-dimensional output. The outputs parameterize a four-dimensional
mean and the $10$ entries of a lower-triangular matrix $C$.
Its diagonal entries use $\operatorname{softplus}(\cdot)+10^{-4}$.
The covariance in standardized coordinates is
\begin{equation}
 V=CC^{\mathsf T},\qquad
 \Sigma_y=0.9V+0.1\operatorname{diag}(\operatorname{diag}V)
                  +0.05^2I_4.
\end{equation}

Here the diagonal term shrinks cross-channel covariance and the identity
term provides a variance floor. The output layer is initialized to
predict zero mean and identity covariance. Network evaluation uses
float32, while likelihoods and energy gaps use float64 Cholesky
factorization and triangular solves.

\paragraph{Training and inference setup.}
We train a separate model for each dataset, sharing its parameters across
all categories. Four normal scans per category are used, including the
scan supplying the nominal surface. We use AdamW with learning rate
$10^{-3}$, weight decay $10^{-4}$, batch size $4096$, $100$ updates per
epoch, and train for $100$ epochs. The gradient norm is clipped at $5$,
and we use base seed $42$. Sampling selects categories and scans
uniformly, followed by vertices in proportion to their surface areas.
Model selection uses held-out normal scans and fold-specific normalization.
For Real3D-AD and Anomaly-ShapeNet, three folds each hold out one non-reference scan per
category while retaining the reference scan for fitting. We select the
epoch minimizing mean validation negative log likelihood and refit a
new model using all training scans. At inference, raw responses and
geometry descriptors are barycentrically interpolated to projected
query points before normalization and network evaluation. Point scores
are the energy gaps; the object score averages their largest $1\%$.

\paragraph{Surface preparation and field lifting.}
We reconstruct one nominal mesh per category using pretrained NKSR and
normalize lengths by its bounding-box diagonal. Each scan undergoes
rigid geometric initialization and robust ICP refinement. Signed
point-to-surface residuals are lifted using the $32$ nearest projected
samples at each nominal vertex. We retain samples whose nominal face
normal differs from the vertex normal by less than $60^\circ$.
Weights combine a Gaussian distance kernel and squared normal agreement.
The Gaussian bandwidth is the larger of twice the local vertex spacing
and the median neighbor distance. Starting from the weighted mean,
we apply three Huber reweighting updates, with the threshold set to
$1.5 \times 1.4826$ times the weighted median of absolute
deviations from the current estimate. Harmonic extension keeps observed values fixed and minimizes
Dirichlet energy elsewhere on connected components containing observations.

\paragraph{Surface operators and spatial scales.}
We use a lumped vertex-area mass matrix $M$ and a symmetric
positive-semidefinite cotangent stiffness matrix $L$. Each equilibrium
is computed by solving the sparse system
\begin{equation}
 (M+\ell_j^2L)\mathbf u_j=M\widetilde{\mathbf f},
 \qquad
 \ell_j=2^j h_0,\quad j=0,1,2.
\end{equation}
The base length is $h_0=\max(2h_{\mathrm{mesh}},h_{\mathrm{sampling}})$,
where $h_{\mathrm{mesh}}$ is the median nominal vertex spacing.
For $h_{\mathrm{sampling}}$, we project the reference scan onto the mesh,
compute each vertex's median distance to its $32$ nearest projected
samples, and take the area-weighted median across vertices. Operators
and lengths remain fixed across scans; open boundaries use the natural
zero-flux condition.

\paragraph{Nominal geometry descriptors.}
We compute two deterministic statistics on each category's nominal
mesh. Let $\mathcal{N}_K(v)$ contain vertex $v$ and its $K-1$
nearest vertices under shortest-path distance along mesh edges,
with edge lengths as costs. We use $K=512$ by default; Appendix~\ref{app:descriptor_sensitivity}
reports sensitivity to this choice.
Let $p_v$, $n_v$, and $a_v$ denote the normalized vertex position,
unit vertex normal, and lumped vertex area, respectively.
The neighborhood weights are
\begin{equation}
w_{vu}
=
\frac{a_u}{\sum_{z\in\mathcal{N}_K(v)}a_z}.
\end{equation}
We define normal variation and the normal-height ratio as
\begin{equation}
\begin{aligned}
h_{\mathrm{nv}}(v)
&=
\sum_{u\in\mathcal{N}_K(v)}
w_{vu}\bigl(1-|n_u^\top n_v|\bigr),\\
h_{\mathrm{nh}}(v)
&=
\left(
\frac{
\sum_{u\in\mathcal{N}_K(v)}
w_{vu}\bigl[(p_u-p_v)^\top n_v\bigr]^2
}{
\sum_{u\in\mathcal{N}_K(v)}
w_{vu}\|p_u-p_v\|_2^2
}
\right)^{1/2}.
\end{aligned}
\end{equation}
The raw descriptor is
$h(v)=[h_{\mathrm{nv}}(v),h_{\mathrm{nh}}(v)]^\top
\in\mathbb{R}^2$.
The first statistic measures normal disagreement without depending
on normal orientation signs. The second is the RMS displacement
along the central normal divided by the RMS spatial displacement
within the neighborhood.

Descriptors are computed once on the nominal mesh and shared
by all scans of that category. 
Each component is standardized
using normal-training statistics pooled across all categories within each dataset, with equal scan
weights and vertex-area weighting within scans; standard
deviations are floored at $10^{-6}$. At projected query points,
raw descriptors are barycentrically interpolated before applying
the fixed training normalization.

\paragraph{Response coordinates and normalization.}
The implementation models
$\mathbf a=[f,b_0,b_1,b_2]^\top$.
Since $f=\sum_{j=0}^{3}b_j$ at the modeled locations,
this is an invertible change of coordinates from the four bands,
with $b_3=f-\sum_{j=0}^{2}b_j$.
We standardize responses as
$\mathbf y=\mathbf D^{-1}(\mathbf a-\mathbf m)$,
where $\mathbf m$ and the diagonal scale matrix $\mathbf D$
are estimated from pooled normal training scans across all
categories within each dataset.
We use equal category and scan weights and vertex-area weighting
within each scan.
Standard deviations are floored at $10^{-8}$.
The same normalization is applied to every category and remains
fixed at inference.
Transforming the predicted mean and covariance back to band
coordinates preserves the quadratic energy gap exactly.

\subsection{Properties of the surface response operator}
\label{app:surface_operator_properties}

We summarize the variational and spectral properties underlying the multiscale
responses on a fixed nominal surface $\mathcal M$.

\paragraph{Optimality and boundary condition.}
For every test function $v\in H^1(\mathcal M)$, stationarity of the
fidelity--Dirichlet objective and surface integration by parts give
\begin{equation}
\begin{aligned}
0
&= \int_{\mathcal M}(u_\ell-\widetilde f)v\,dA
 + \ell^2\int_{\mathcal M}
   \nabla_{\mathcal M}u_\ell\cdot\nabla_{\mathcal M}v\,dA \\
&= \int_{\mathcal M}
   (u_\ell-\widetilde f-\ell^2\Delta_{\mathcal M}u_\ell)v\,dA
 + \ell^2\int_{\partial\mathcal M}
   v\,\partial_\nu u_\ell\,ds .
\end{aligned}
\label{eq:app_surface_first_variation}
\end{equation}
Thus $(I-\ell^2\Delta_{\mathcal M})u_\ell=\widetilde f$ in the weak sense,
with the natural condition $\partial_\nu u_\ell=0$ on open boundaries.
Here $\nu$ is the outward unit co-normal, tangent to the surface and
normal to its boundary. The boundary term is absent on a closed surface.

\paragraph{Unique discrete equilibrium.}
With positive lumped vertex areas, the mass matrix satisfies $M\succ0$,
while the symmetric cotangent stiffness matrix satisfies $L\succeq0$.
For any nonzero vertex vector $z$,
\begin{equation}
z^{\mathsf T}(M+\ell^2L)z
=z^{\mathsf T}Mz+\ell^2z^{\mathsf T}Lz>0.
\label{eq:app_surface_positive_definite}
\end{equation}
Consequently, $(M+\ell^2L)u_\ell=M\widetilde f$ has a unique solution.
The fidelity term removes the ambiguity associated with the Laplacian's
constant modes, including on disconnected components.

\paragraph{Spectral response and stability.}
Let $L\phi_k=\lambda_k M\phi_k$ with
$\phi_k^{\mathsf T}M\phi_r=\delta_{kr}$ and $\lambda_k\geq0$.
Writing $\widetilde f=\sum_k a_k\phi_k$, where
$a_k=\phi_k^{\mathsf T}M\widetilde f$, gives
\begin{equation}
u_\ell=\sum_k H_\ell(\lambda_k)a_k\phi_k,
\qquad
H_\ell(\lambda)=\frac{1}{1+\ell^2\lambda}.
\label{eq:app_surface_spectral_response}
\end{equation}
Larger $\lambda$ represents more rapid spatial variation. Increasing $\ell$
attenuates these modes more strongly, while $H_\ell(0)=1$ preserves constants.
Since $0<H_\ell(\lambda)\leq1$, the response does not amplify input
perturbations in the area-weighted norm:
$\|\delta u_\ell\|_M\leq\|\delta\widetilde f\|_M$, where
$\|z\|_M^2=z^{\mathsf T}Mz$. This stability statement holds for fixed surface
operators and scales.

\paragraph{Band reconstruction and energy.}
The bands defined in the main text have spectral responses
\begin{equation}
\begin{aligned}
G_0(\lambda)&=1-H_{\ell_0}(\lambda),
&G_J(\lambda)&=H_{\ell_{J-1}}(\lambda),\\
G_j(\lambda)&=H_{\ell_{j-1}}(\lambda)-H_{\ell_j}(\lambda),
&&j=1,\ldots,J-1.
\end{aligned}
\label{eq:app_surface_band_filters}
\end{equation}
This spectral-multiplier interpretation connects our multiscale
responses to spectral graph wavelet constructions
\citep{hammond2011wavelets}. Here, the band filters arise from
differences between screened-Poisson equilibrium responses.
The intermediate bands capture changes between successive smoothing scales.
Telescoping yields $\sum_{j=0}^{J}G_j(\lambda)=1$ and hence
$\sum_{j=0}^{J}b_j=\widetilde f$. The same identity holds after linear
barycentric interpolation; at scoring locations, $\widetilde f=f$.
However, the filters overlap, so the bands are generally not orthogonal in the
$M$-inner product:
\begin{equation}
\|\widetilde f\|_M^2
=\sum_{j=0}^{J}\|b_j\|_M^2
+2\sum_{0\leq j<k\leq J}b_j^{\mathsf T}Mb_k.
\label{eq:app_surface_band_energy}
\end{equation}
Exact reconstruction therefore preserves the input field but does not imply
an orthogonal energy decomposition or an additive decomposition of the learned
joint anomaly score.

\section{Ablation and Diagnostic Analyses}
\label{app:diagnostic_protocols}

\subsection{Component ablations}
\label{app:component_ablations}

Each component-ablation variant in Table~\ref{tab:combined_ablation_all}
is trained independently from scratch.
The modifications are summarized below.
\begin{center}
\small
\begin{tabular}{@{}p{0.32\linewidth}p{0.62\linewidth}@{}}
\toprule
Setting & Modification \\
\midrule
w/o Equilibrium responses
 & Replace the response target with $\bm t=[f]^{\mathsf T}$, and remove equilibrium response channels during both
   training and evaluation. \\
% \addlinespace
% w/o Multiscale decomposition
%     & Use a single band $b_j$, $j\in\{0,\ldots,4\}$, as the response
%    target. Select the band maximizing the arithmetic mean of
%    O-/P-AUROC across both benchmarks, and report all
%    four metrics for that band. \\
\addlinespace
w/o Geometry conditioning
 & Fix the geometry-conditioning input to zero during both
   training and evaluation. \\
\addlinespace
w/o Full covariance
 & Restrict the covariance to a diagonal matrix during training
   and evaluation in the standardized response coordinates $\bm y$,
   retaining geometry-conditioned means and per-coordinate variances. \\  
\bottomrule
\end{tabular}
\end{center}

\subsection{Normal-variation tracking}
\label{app:normal_variation_tracking}

We assess whether geometry conditioning captures the relative variation
of normal responses across surface locations
(Fig.~\ref{fig:geometry_variation}).
Evaluation uses only the normal scans held out from model fitting in
the three-fold protocol; no anomaly or test scans enter this analysis.
The geometry-conditioned model uses the nominal descriptor $\bm h(x)$.
The comparison model is trained separately on the same response targets
with its geometry-conditioning input fixed to zero.
Response and geometry normalization statistics are estimated
globally across categories using only the training normals of the corresponding fold, and both models are
evaluated in the same standardized target coordinates and at identical
held-out locations.

\paragraph{Predicted and observed variation.}
Let $m\in\{\mathrm{geom},\mathrm{zero}\}$ index the two models, with
the appropriate fold model used at each evaluated location $i$.
In standardized response coordinates, we compute
\begin{equation}
 V_i^{\mathrm{pred},m}=\operatorname{tr}\Sigma_i^{(m)},
 \qquad
 V_i^{\mathrm{obs},m}
 =\|\bm y_i-\bm\mu_i^{(m)}\|_2^2.
 \label{eq:app_normal_variation}
\end{equation}
Thus, each model's observed squared deviation is measured about its own
predicted mean.

\paragraph{Common deciles and relative profiles.}
We partition the pooled held-out locations into ten deciles using
$V_i^{\mathrm{pred},\mathrm{geom}}$.
Both models use these same location sets $B_1,\ldots,B_{10}$;
the zero-input model does not define its own bins.
Let $w_i$ denote the evaluation weights, which apply surface-area
weighting within scans and balance scans and categories so that their
contributions are not determined by vertex counts.
For $z\in\{\mathrm{pred},\mathrm{obs}\}$, define
\begin{equation}
 \overline V_k^{z,m}
 =\frac{\sum_{i\in B_k}w_i V_i^{z,m}}
        {\sum_{i\in B_k}w_i},
 \qquad
 \overline V_{\mathrm{all}}^{z,m}
 =\frac{\sum_i w_i V_i^{z,m}}{\sum_i w_i},
 \qquad
 \widetilde V_k^{z,m}
 =\frac{\overline V_k^{z,m}}{\overline V_{\mathrm{all}}^{z,m}}.
 \label{eq:app_benchmark_variation_profiles}
\end{equation}
Each curve in panels (a) and (b) is divided by its own benchmark-wide
mean, yielding a relative variation profile.
This analysis evaluates relative variation tracking rather than
absolute covariance calibration.
% AUTHOR CHECK: state whether decile cut points use point-count quantiles
% or weighted quantiles; the brief specifies weighted averages but not
% the quantile convention. Record the fold checkpoint-selection rule.

\paragraph{Category-wise profile error and uncertainty.}
For panel (c), we retain the same bin membership and form weighted
profiles within each category $c$.
Let $\overline V_{ck}^{z,m}$ be the weighted mean over category-$c$
locations in bin $k$, and $\overline V_c^{z,m}$ the corresponding
category-wide mean. We define
\begin{equation}
 \widetilde V_{ck}^{z,m}
 =\frac{\overline V_{ck}^{z,m}}{\overline V_c^{z,m}},
 \qquad
 \epsilon_c^{(m)}
 =\frac{
   \sum_{k:w_{ck}>0} w_{ck}
   \left|
      \log\widetilde V_{ck}^{\mathrm{obs},m}
      -\log\widetilde V_{ck}^{\mathrm{pred},m}
   \right|
 }{\sum_k w_{ck}},
 \label{eq:app_category_profile_error}
\end{equation}
where $w_{ck}$ is the total evaluation weight of category-$c$ locations
in bin $k$.
Lower error indicates closer agreement between the predicted and
observed relative profiles.
Each point represents one category, connecting lines link the same
category across models, and the large diamonds indicate the median
across categories.
A one-sided paired Wilcoxon signed-rank test supports lower category-wise profile errors with geometry conditioning on both Anomaly-ShapeNet ($p = 8.6153 \times 10^{-7}$) and Real3D-AD ($p = 0.0024414$).
The 95\% confidence intervals are estimated with 2,000 hierarchical bootstrap replicates, resampling categories and held-out scans within categories rather than individual vertices.

\paragraph{Held-out normal likelihood.}
We additionally evaluate mean negative log likelihood on the held-out normal validation folds, without decile binning.
Compared with the zero-input model, geometry conditioning reduces mean NLL by 0.551 nats on Anomaly-ShapeNet and 0.777 nats on Real3D-AD.

\subsection{Strict matched-pair response analysis}
\label{app:strict_matched_pairs}

We evaluate whether normal and anomalous regions with comparable
discrepancy magnitudes and nominal geometry exhibit different multiscale
response profiles and normal-referenced energy gaps
(Fig.~\ref{fig:matched_response_profiles}). Here, a region denotes a selected
set of response points.

\paragraph{Pair construction.}
For each anomalous scan, we form an anomalous region $R_{\mathrm A}$
from at most 512 ground-truth-positive response points.
For each candidate normal scan in the same category, we select a normal
region $R_{\mathrm N}$ containing the same number of points using
nearest-neighbor selection in geometry-descriptor space.
We define the regional discrepancy magnitude as
\begin{equation}
 r(R)=\operatorname{TopMean}_{5\%}
       \bigl(\{|f(x)|:x\in R\}\bigr),
 \label{eq:app_matching_magnitude}
\end{equation}
where $\operatorname{TopMean}_{5\%}$ averages the largest $5\%$ of
the supplied values.
We retain a candidate pair only when the regional signed residuals
have the same sign and all three conditions hold:
\begin{equation}
 \rho(R_{\mathrm N},R_{\mathrm A})
 :=\frac{\max\{r(R_{\mathrm N}),r(R_{\mathrm A})\}}
         {\min\{r(R_{\mathrm N}),r(R_{\mathrm A})\}}
 \leq 1.25,
 \qquad d_h\leq 0.50,
 \qquad |\eta_{\mathrm N}-\eta_{\mathrm A}|\leq 0.05.
 \label{eq:app_matching_constraints}
\end{equation}
Here $d_h$ is the root-mean-square difference between the standardized
geometry descriptors used for matching, and $\eta_{\mathrm N}$ and
$\eta_{\mathrm A}$ are the valid-support fractions of the two regions.
Among eligible candidates, we choose the normal region with the smallest
matching cost, obtained by summing the residual-ratio, geometry-distance,
and support-difference terms after normalization by their respective
tolerances. Pair selection uses neither localization performance nor
energy-gap scores.

\paragraph{Response profiles and regional scores.}
For a scalar quantity $z$, write
$\langle z\rangle_R=|R|^{-1}\sum_{x\in R}z(x)$.
With the four response bands $b_0,\ldots,b_3$, the raw band-energy shares are
\begin{equation}
 q_j^{\mathrm{raw}}(R)
 =\frac{\langle b_j^2\rangle_R}
        {\sum_{k=0}^{3}\langle b_k^2\rangle_R},
 \qquad j=0,\ldots,3.
 \label{eq:app_raw_band_shares}
\end{equation}
Let $\bm\mu_b(x)$ and $\Sigma_b(x)$ denote the learned normal mean and
covariance expressed in band coordinates.
We standardize each band by its marginal normal distribution and compute
\begin{equation}
 e_j(x)
 =\frac{b_j(x)-\mu_{b,j}(x)}{\sqrt{[\Sigma_b(x)]_{jj}}},
 \qquad
 q_j^{\mathrm{ref}}(R)
 =\frac{\langle e_j^2\rangle_R}
        {\sum_{k=0}^{3}\langle e_k^2\rangle_R}.
 \label{eq:app_referenced_band_shares}
\end{equation}
Both profiles are ratios of regional mean squared responses.
The normal-referenced shares use marginal standardization to describe
response composition; they are not an exact additive decomposition of
the joint energy gap when the band-coordinate covariance has
off-diagonal entries.

Writing $E(x)=s(x)$ for the pointwise joint energy gap defined in the
main text, we score a region by
\begin{equation}
 E_R=\operatorname{TopMean}_{5\%}
     \bigl(\{E(x):x\in R\}\bigr).
 \label{eq:app_region_energy}
\end{equation}
The top-$5\%$ selection in this regional score is performed on energy
gaps, separately from the discrepancy-based selection in
Eq.~\ref{eq:app_matching_magnitude}.

Panels (a) and (b) report the benchmark-wide median and interquartile
range of the regional shares across retained pairs, separately for
normal and anomalous regions. Panel (c) shows one point per pair,
with normal energy on the horizontal axis and anomalous energy on
the vertical axis; the gray line marks $y=x$.
We additionally summarize the fraction of pairs with
$E_{R_{\mathrm A}}>E_{R_{\mathrm N}}$, the median paired ratio
$E_{R_{\mathrm A}}/E_{R_{\mathrm N}}$.
A one-sided paired Wilcoxon signed-rank test supports higher energy gaps in anomalous regions than in their matched normal regions ($p = 1.41 \times 10^{-23}$).

\section{Additional Experiments and Analyses}

\subsection{Reference selection and random-seed sensitivity}
\label{app:reference_seed_sensitivity}

\input{tables/app_analysis}

\input{tables/random_seed_category}

\paragraph{Nominal-reference selection.}
We vary the seed used for nominal-reference selection across five runs, with the training seed fixed.
Table~\ref{tab:seed_sensitivity} reports the mean and standard deviation of category-macro O/P-AUROC.

\paragraph{Random-seed sensitivity.}
For Real3D-AD, we repeat the full pipeline with three random seeds,
including the original baseline run.
Table~\ref{tab:random_seed_sensitivity} reports per-category and category-macro
results as mean and sample standard deviation across runs.

\subsection{Sensitivity to Descriptor Neighborhood Size}
\label{app:descriptor_sensitivity}
Table~\ref{tab:geometry_descriptor_ablation} evaluates sensitivity
to the geometry descriptor's neighborhood size $K$.
P-AUROC varies by at most 0.7 percentage points across the tested
settings.

\begin{figure}[t]
  \centering

  \includegraphics[width=1.0\linewidth, trim={0 0 0 0mm},clip]{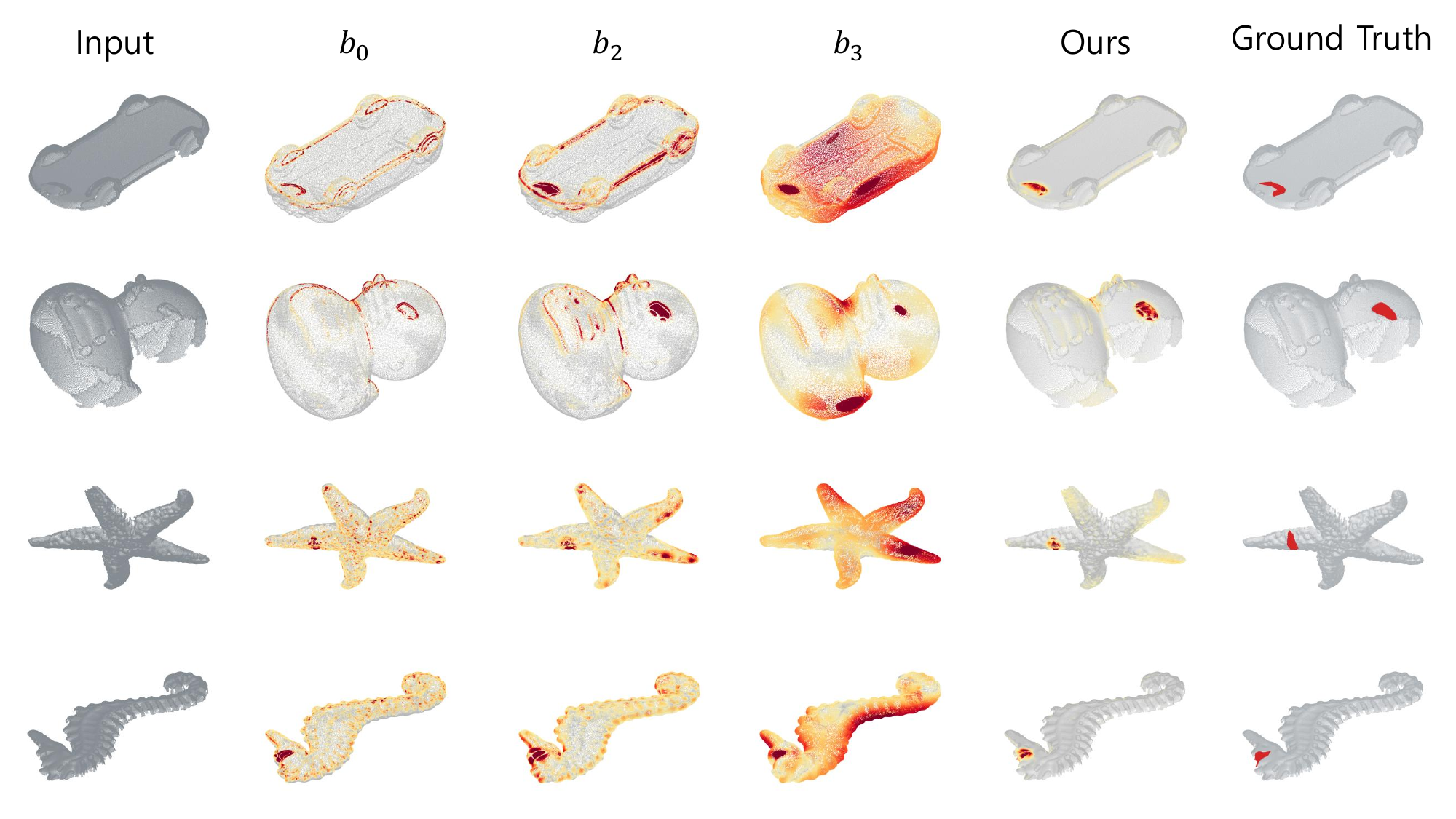}  
  
  \caption{
    Qualitative results on Real3D-AD. Columns show input scans, selected band responses (\(b_0,b_2,b_3\)), final energy-gap scores, and ground-truth annotations.
}
  \label{fig:qualitative}
\end{figure}

\begin{figure}[t]
  \centering

  \includegraphics[width=1.0\linewidth, trim={0 0 0 0mm},clip]{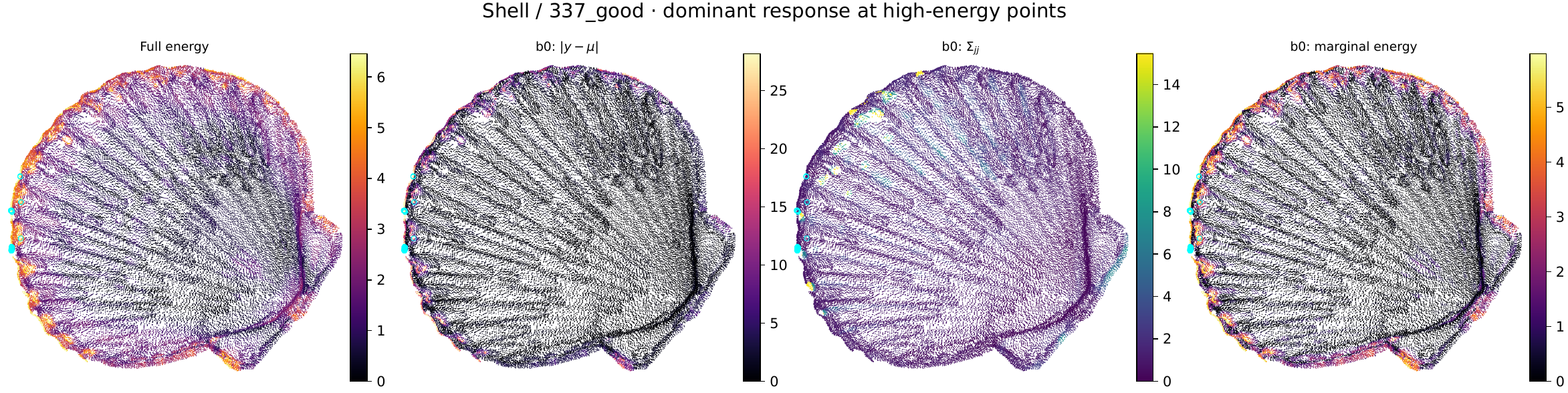}  
  
  \caption{
\textbf{Analysis on the Shell category.}
The normal scan \texttt{337\_good} nevertheless produces high anomaly
scores near the outer rim and the terminations of its repeated ridges.
The absolute deviation of the \(b_0\) response from its predicted normal mean, the geometry-conditioned predicted
variance, and the corresponding marginal energy are shown at the same
surface locations. High marginal energies co-localize with large
$b_0$ residuals without a corresponding collapse of the predicted
variance, consistent with a fine-response mismatch with the learned normal
reference. Since object-level scoring aggregates the top $1\%$ of
point scores, these sparse ridge-associated false positives can
disproportionately increase the scan score.
}
\label{fig:shell_failure}
\end{figure}

\subsection{Computational Cost}
\label{sec:computational_cost}

Table~\ref{tab:computational_cost} compares the parameter counts
and FLOPs of our method with MC3D-AD and SeDiR.
Our method uses only $0.005262$M trainable parameters,
compared with $34.16$M and $33.25$M, respectively.
This compact parameterization follows from computing multiscale
responses with fixed surface operators and learning their
geometry-conditioned normal statistics using a small MLP.
The reported computational cost is $259.78$ GFLOPs,
corresponding to reductions of $40.9\%$ and $48.9\%$
relative to MC3D-AD and SeDiR, respectively. The reported FLOPs include registration, field lifting,
and multiscale equilibrium solves, in addition to network
evaluation.

\subsection{Qualitative Results}
Figure~\ref{fig:qualitative} shows selected Real3D-AD
examples with individual band responses, final energy-gap maps,
and ground-truth annotations. Individual bands respond to both
defects and normal surface structures, while the final
geometry-conditioned scores concentrate more closely on the
defects.

\input{shell_registration_failure}

\subsection{Analysis of the Shell Category}
\label{app:shell_analysis}

The reported Real3D-AD benchmark results include Shell, whose
object-level performance is substantially lower than that of the
remaining categories.
Table~\ref{tab:shell_score_separation} shows a reversal in its score
ordering: the median anomalous score is only 0.63 times the median
normal score, compared with 14.04 for the pooled scans from the other
eleven categories.
Its O-AUROC is 37.1\%, compared with a category-macro value of 88.4\%
for the remaining categories.
Figure~\ref{fig:shell_failure} shows that high scores on a normal Shell scan concentrate
near ridge endings and the outer rim, where the fine response departs
substantially from its predicted normal mean.
These localized mismatches can strongly affect the top-1\% object
score.

We next examine how pose-recovery failures are distributed across
categories (Table~\ref{tab:shell_registration_recovery}).
Shell recovers in 45 of 60 trials (75.0\%), whereas the other eleven
categories recover in 659 of 660 trials (99.8\%).
Thus, 15 of the 16 unrecovered trials on Real3D-AD occur in Shell.
The recovery failures are therefore strongly concentrated in this
category under the tested initial-pose perturbations.
Its repeated ridges provide a plausible source of alignment ambiguity,
consistent with this pattern.

The full-pipeline random-seed results provide a complementary view
(Table~\ref{tab:random_seed_sensitivity}).
Category-macro O/P-AUROC is
$84.18 \pm 0.16$ / $92.21 \pm 0.53$\%, close to the baseline 84.12/92.71\%.
Shell, however, exhibits the largest O-AUROC variation across runs, with a standard deviation of 8.66 percentage points.
Together, these results show that the overall benchmark gains coexist
with particularly high sensitivity in Shell, as reflected in both pose recovery and object-level performance across runs.

\end{document}

%% file: math_commands.tex
\usepackage{amsmath,amsfonts,bm}

\def\eqref#1{equation~\ref{#1}}
\def\1{\bm{1}}

\DeclareMathAlphabet{\mathsfit}{\encodingdefault}{\sfdefault}{m}{sl}
\SetMathAlphabet{\mathsfit}{bold}{\encodingdefault}{\sfdefault}{bx}{n}

%% file: tables/real3d_pauroc.tex
\begin{table*}[t]
\centering
%\caption{Quantitative comparison of AUROC(\%) at the point levels on Real3D-AD across 12 categories. The best and second-best results
% are highlighted in bold and underline, respectively. Methods in the upperblock are trained and evaluated in the single-category setting, while methods in the lowerblock use a unified model for the multi-category setting across all 12 categories.}
\caption{
\yj{Point-level AUROC (\%) on Real3D-AD across 12 categories.}
\yj{Best in bold, second-best underlined.}
\yj{The upper block trains and evaluates one model per category; the lower block uses one unified model for all categories.}
}
\label{tab:real3dad_p_auroc}

\setlength{\tabcolsep}{3.5pt} % 열 간격을 살짝 줄여 깔끔하게 정렬
\renewcommand{\arraystretch}{1.15} % 행 간격을 살짝 넓혀 가독성 향상

\resizebox{\textwidth}{!}{%
\begin{tabular}{lccccccccccccc}
\toprule
Method & Airplane & Car & Candybar & Chicken & Diamond & Duck & Fish & Gemstone & Seahorse & Shell & Starfish & Toffees & Mean \\
\midrule
\multicolumn{13}{c}{\textit{Category-specific Learning}} \\ \midrule
PatchCore(FPFH) (CVPR22’) & 56.2 & 75.4 & 78.0 & 42.9 & 82.8 & 26.4 & 82.9 & 91.0 & 73.9 & 73.9 & 60.6 & 74.7 & 68.2 \\
M3DM (CVPR23’)& 54.7 & 60.2 & 67.9 & 67.8 & 60.8 & 66.7 & 60.6 & 67.4 & 56.0 & 73.8 & 53.2 & 68.2 & 62.0 \\
Reg3D-AD (NeurIPS23’) & 63.1 & 71.8 & 72.4 & 67.6 & 83.5 & 50.3 & 82.6 & 54.5 & 81.7 & 81.1 & 61.7 & 75.9 & 70.5 \\
R3D-AD (ECCV24’) & 59.4 & 55.7 & 59.3 & 62.0 & 55.5 & 63.5 & 57.3 & 66.8 & 56.2 & 57.8 & 60.8 & 56.8 & 59.2 \\
ISMP (AAAI25’) & 75.3 & 83.6 & 89.5 & 79.8 & 92.6 & 87.6 & 88.6 & 85.7 & 81.3 & 83.9 & 64.1 & 89.5 & 83.6 \\

PO3AD (CVPR25’) & 71.5 & 57.4 & 76.3 & 56.3 & 61.4 & 64.4 & 87.7 & 53.0 & 58.5 & 54.2 & 65.9 & 72.9 & 65.0 \\
% Reg2Inv (NeurIPS25’) & 92.3 & 94.4 & 96.9 & 91.0 & 97.9 & 93.7 & 84.6 & 90.7 & 64.5 & 90.6 & 84.0 & 73.7 & 87.8 \\
PASDF (ICCV25’) &  77.7 & 80.2 & 54.6 & 76.8 & 69.9 & 78.2 & 83.7 & 65.4 & \underline{88.7} & 64.8 & 70.3 & 83.8 & 74.5 \\
Reg2Inv (NeurIPS25’) & \textbf{92.3} & \underline{94.4} & \underline{96.9} & \underline{91.0} & \underline{97.9} & \textbf{93.7} & 84.6 & 90.7 & 64.5 & \textbf{90.6} & \underline{84.0} & 73.7 & \underline{87.8}  \\
PA3AD (PR26’) & 74.2 & 88.0 & 74.9 & 89.0 & 86.1 & 87.8 & 91.0 & 78.7 & 88.5 & 88.0 & 76.8 & 83.2 & 83.9 \\
AF3AD (ECCV26’) & 78.3 & 75.9 & 93.5 & 75.4 &\textbf{98.4}& 82.7 & 95.7 & \underline{91.6} & 81.9 & \underline{84.8} & 80.0 & 95.0 & 86.1 \\
AARD (CVPR26’) &  83.5 & 80.1 & 85.7 & 90.6 & 88.6 & 89.4 & 91.7&  \textbf{92.6} & 85.2 & 84.6 & 78.5 & 80.6 & 86.0 \\

\midrule
\multicolumn{13}{c}{\textit{Unified Learning}} \\ \midrule
MC3D-AD (IJCAI25’) & 62.8 & 81.9 & 91.0 & 64.0 & 94.2 & 82.2 & 93.2 & 45.8 & 65.9 & 77.8 & 69.0 & 93.4 & 76.8 \\
SeDiR (CVPR26’) & 66.6 & 90.8 & 95.1 & 63.2 & 97.7 & 83.4 & \underline{96.7} & 54.7 & 73.9 & 79.8 & 70.9 & \underline{94.0} & 80.6 \\
% Ours (category-speicific) &
% \textbf{88.4} & \textbf{98.6} & \textbf{98.4} & \textbf{92.0} & \textbf{98.2} &
% \textbf{90.1} &
% \textbf{99.6 }&
% 86.1 &
% \textbf{98.8} &
% 63.9 &
% \textbf{97.6} &
% \textbf{99.0} &
% \textbf{92.6} \\

\textbf{Ours }&
\underline{88.6} & \textbf{98.2} & \textbf{98.2} & \textbf{92.3} & 97.2 & \underline{89.9} &
\textbf{99.5} & 86.9 & \textbf{98.9} & 66.5 & \textbf{97.7} & \textbf{98.6} &
\textbf{92.7} \\
% \midrule
% \multicolumn{13}{c}{\textit{Training-Free}} \\ \midrule
% Ours (TF) & \textbf{86.2} & \textbf{94.0} & \textbf{97.2} & \textbf{91.4} & \underline{95.8} & \underline{88.9} & \textbf{99.1} & \underline{85.4} & \textbf{98.7} & 67.2 & \textbf{97.5} & \textbf{96.8} & \textbf{91.5} \\
\bottomrule
\end{tabular}%
}
\end{table*}

%% file: tables/ASN_pauroc.tex
\begin{table*}[t]
\centering
\caption{Comparison of point-level AUROC(\%) on the Anomaly-ShapeNet.}
\label{tab:anomaly_shapenet}

\setlength{\tabcolsep}{2.5pt} % 열 간격을 살짝 줄여 깔끔하게 정렬
\renewcommand{\arraystretch}{1.15} % 행 간격을 살짝 넓혀 가독성 향상

\resizebox{\textwidth}{!}{%
\begin{tabular}{l|ccccccccccccccccccccc}
\toprule
Method & ashtray0 & bag0 & bottle0 & bottle1 & bottle3 & bowl0 & bowl1 & bowl2 & bowl3 & bowl4 & bowl5 & bucket0 & bucket1 & cap0 & cap3 & cap4 & cap5 & cup0 & cup1 & eraser0 & headset0 \\
\midrule

\multicolumn{22}{c}{\textit{Category-specific Learning}} \\ \midrule
PatchCore(FPFH) & 59.7 & 57.4 & 65.4 & 68.7 & 51.2 & 52.4 & 53.1 & 62.5 & 32.7 & 72.0 & 35.8 & 45.9 & 57.1 &
47.2 & 65.3 & 59.5 & 79.5 & 65.5 & 59.6 & 81.0  & 58.3\\

M3DM & 57.7 & 63.7 & 66.3 & 63.7 & 53.2 & 65.8 & 66.3 & 69.4 & 65.7 & 62.4 & 48.9 & 69.8 & 69.9 & 53.1 & 60.5 & 71.8 & 65.5 & 71.5 & 55.6 & 71.0 & 58.1 \\ 

Reg3D-AD & 59.7 & 71.5 & 88.6 & 69.6 & 52.5 & 77.5 & 61.5 & 59.3 & 65.4 & 80.0 & 69.1 & 61.9 & 75.2 & 63.2 & 71.8 & 81.5 & 46.7 & 68.5 & 69.8 & 75.5 & 58.0 \\
IMRNet & 67.1 & 66.8 & 55.6 & 70.2 & 64.1 & 78.1 & 70.5 & 68.4 & 59.9 & 57.6 & 71.5 & 58.5 & 77.4 & 71.5 & 70.6 & 75.3 & 74.2 & 64.3 & 68.8 & 54.8 & 70.5 \\
ISMP & 86.5 & 73.4 & 72.2 & 86.9 & 74.0 & 76.2 & 70.2 & 70.6 & 85.1 & 75.3 & 73.3 & 54.5 & 68.3 & 67.2 & 77.5 & 66.1 & 77.0 & 55.2 & 85.1 & 52.4 & 47.2 \\ 
PO3AD & 96.2 & 94.9 & 91.2 & 84.4 & 88.0 & 97.8 & 91.4 & 91.8 & 93.5 & 96.7 & 94.1 & 75.5 & 89.9 & 95.7 & 94.8 & 94.0 & 86.4 & 90.9 & 93.2 & 97.4 & 82.3 \\
PASDF & 91.9 & 95.8 & 95.1 & 92.6 & \underline{94.8} & 96.3 & 90.0 & 81.6 & 93.9 & 86.5 & 90.9 & 87.5 & 82.4 & 94.8 & 86.1 & 89.4 & 92.0 & \underline{94.8} & 88.4 & 94.5 & 86.3 \\
Reg2Inv & 78.5 & \textbf{99.1} & \textbf{99.5} & 84.9 & 81.7 & \underline{98.3} & 82.8 & 82.2 & 76.1 & 78.8 & 82.4 & 61.0 & 85.5 & 86.1 & 94.5 & 86.4 & \underline{97.0} & 79.8 & 88.1 & \underline{98.0} & 94.6 \\

PA3AD & 96.3 & 96.5 & 95.8 & 91.5 & 94.0 & 97.1 & 88.3 & 93.4 & 96.4 & \underline{98.4} & 94.8 & 90.0 & 92.0 & 95.9 & 95.5 & 94.5 & 96.3 & 97.5 & \underline{95.8} & \underline{98.0} & 86.1 \\

AF3AD & 83.7 & 93.0 & 98.6 & \underline{94.0} & 88.7 & 94.1 & 89.2 & \textbf{97.3} & \underline{97.0} & 95.9 & 94.0 & 75.9 & \underline{95.4} & 95.7 & 96.4 & \textbf{98.0} & 95.9 & 93.8 & 88.2 & 94.6 & \underline{96.6} \\

AARD & \underline{97.1} & 93.1 & \underline{95.5} & 92.7 & 93.4 & 97.3 & \underline{98.2} & \underline{96.6} & 95.8 & 98.1 & \textbf{97.7} & \underline{88.2} & 95.1 & \underline{96.0} & 96.2 & \underline{96.8} & 94.9 & 94.5 & 95.7 & 97.0 & 86.6 \\
\midrule \multicolumn{22}{c}{\textit{Unified Learning}} \\ \midrule

MC3D-AD & 80.1 & 81.5 & 89.5 & 88.3 & 90.1 & 82.7 & 53.4 & 60.7 & 78.3 & 65.4 & 55.2 & 79.0 & 89.5 & 86.7 & 92.2 & 88.0 & 88.5 & 82.9 & 71.5 & 85.6 & 66.6 \\
SeDiR & 76.4 & 89.8 & 91.1 & 89.8 & 94.5 & 86.6 & 70.0 & 79.5 & 86.9 & 80.6 & 64.6 & 71.7 & 88.4 & 90.0 & \underline{97.2} & 94.0 & 95.0 & 87.1 & 84.2 & 74.8 & 70.8 \\

% Ours (category)
% \textbf{99.0} &
% \textbf{97.9} &
% \textbf{99.5} &
% \textbf{98.4} &
% \textbf{97.0 }&
% \textbf{99.4} &
% \textbf{98.4} &
% 90.2 &
% \textbf{99.8 }&
% \textbf{98.8} &
% \underline{95.9} &
% \textbf{92.4} &
% \textbf{96.0} &
% \textbf{97.9} &
% \textbf{97.8} &
% \underline{95.5} &
% \textbf{98.4 }&
% \textbf{99.5 }&
% \textbf{99.4 }&
% \textbf{99.4 }&
% \textbf{99.0 }\\

\textbf{Ours} &
\textbf{98.9} & \textbf{97.9} & \textbf{99.5} & \textbf{98.4} & \textbf{97.7} & \textbf{99.3} & \textbf{98.8} &
93.0 & \textbf{99.7} & \textbf{98.5} & \underline{96.0} & \textbf{92.5} & \textbf{95.9} & \textbf{97.5} &
\textbf{97.6} & 95.7 & \textbf{98.4} & \textbf{99.4} & \textbf{99.2} & \textbf{99.4} & \textbf{98.8} \\

% \midrule \multicolumn{22}{c}{\textit{Training-Free}} \\ \midrule
% Ours (TF) & \textbf{97.6} & \textbf{99.2} & \textbf{99.9} & \textbf{97.8} & \textbf{97.3} & \textbf{99.8 }& \textbf{98.5 }& \underline{90.5} & \textbf{99.9 }& \textbf{98.1} & \underline{93.2} & \textbf{91.3} & \textbf{96.8} & \textbf{98.1} & \underline{97.1} & \textbf{96.0} & \textbf{98.1} &\textbf{ 99.7 }&\textbf{ 97.3} & \textbf{99.9 }& \textbf{96.7} \\

\midrule \midrule
Method & headset1 & helmet0 & helmet1 & helmet2 & helmet3 & jar0 & phone & shelf0 & tap0 & tap1 & vase0 & vase1 & vase2 & vase3 & vase4 & vase5 & vase7 & vase8 & vase9 & \multicolumn{2}{c}{Mean} \\
\midrule
\multicolumn{22}{c}{\textit{Category-specific Learning}} \\ \midrule
PatchCore(FPFH) & 46.4 & 54.8 & 48.9 & 45.5 & 73.7 & 47.8 & 48.8 & 61.3 & 73.3 & 76.8 & 65.5 & 45.3 & 72.1 & 43.0 & 50.5 & 44.7 & 69.3 & 57.5 & 66.3 & \multicolumn{2}{c}{58.0} \\

M3DM & 58.5 & 59.9 & 42.7 & 62.3 & 65.5 & 54.1 & 35.8 & 55.4 & 65.4 & 71.2 & 60.8 & 60.2 & 73.7 & 65.8 & 65.5 & 64.2 & 51.7 & 55.1 & 66.3 & \multicolumn{2}{c}{61.6} \\

Reg3D-AD & 62.6 & 60.0 & 62.4 & 82.5 & 62.0 & 59.9 & 59.9 & 68.8 & 58.9 & 74.1 & 54.8 & 60.2 & 40.5 & 51.1 & 75.5 & 62.4 & 88.1 & 81.1 & 69.4 & \multicolumn{2}{c}{66.8} \\
IMRNet & 47.6 & 59.8 & 60.4 & 64.4 & 66.3 & 76.5 & 74.2 & 60.5 & 68.1 & 69.9 & 53.5 & 68.5 & 61.4 & 40.1 & 52.4 & 68.2 & 59.3 & 63.5 & 69.1 & \multicolumn{2}{c}{65.0} \\
ISMP & 84.3 & 61.5 & 60.3 & 56.8 & 52.2 & 66.1 & 60.0 & 70.1 & 84.4 & 67.8 & 68.7 & 53.4 & 77.3 & 62.2 & 54.6 & 58.0 & 74.7 & 73.6 & 82.3 & \multicolumn{2}{c}{69.1} \\

PO3AD & 90.7 & 87.8 & 94.8 & 93.2 & 84.6 & 87.1 & 81.0 & 66.3 & 78.3 & 69.2 & 95.5 & 88.2 & 97.8 & 88.4 & 90.2 & 93.7 & 98.2 & 95.0 & 95.2 & \multicolumn{2}{c}{89.8} \\
PASDF & 89.1 & 81.6 & 64.6 & 80.9 & \underline{95.8} & 95.9 & 95.1 & 86.5 & 88.4 & 90.2 & 94.4 & 79.7 & 95.6 & 86.8 & 89.9 & 91.5 & 95.9 & 90.9 & 86.3 & \multicolumn{2}{c}{89.7} \\

Reg2Inv & \underline{97.0} & \underline{92.5} & 90.6 & 89.1 & 95.6 & \underline{98.2} & \textbf{99.2} & 63.2 & \underline{91.8} & 86.9 & 98.0 & 70.5 & \underline{99.7} & 84.4 & 92.7 & 87.9 & 86.3 & 93.4 & 97.1 & \multicolumn{2}{c}{88.2}  \\

PA3AD & 92.2 & 84.6 & \underline{96.1} & \underline{95.2} & 89.9 & 95.3 & 87.9 & 78.0 & 89.4 & 81.7 & 97.4 & \textbf{93.9} & 98.3 & 88.9 & 89.1 & \underline{96.2} & \underline{99.2} & 95.0 & 92.0 & \multicolumn{2}{c}{93.1}  \\

AF3AD & 90.0 & \textbf{94.1} & 78.0 & \textbf{97.4} & 84.5 & 92.9 & 94.3 & 80.3 & 86.1 & \underline{90.7} & \underline{99.0} & 89.3 & 97.9 & \underline{96.1} & \underline{96.5} & 86.1 & 98.4 & \textbf{97.2} & \underline{97.5} & \multicolumn{2}{c}{92.5}  \\

AARD & 96.7 & 86.2 & 90.7 & 86.1 & 89.2 & 90.5 & 86.4 & \underline{89.1} & 85.7 & 82.6 & 98.3 & \underline{92.4} & 98.8 & 93.6 & 93.6 & \underline{96.2} & 98.5 & \underline{ 97.1} & \textbf{98.7} & \multicolumn{2}{c}{\underline{93.6}} \\

\midrule \multicolumn{22}{c}{\textit{Unified Learning}} \\ \midrule
MC3D-AD & 70.9 & 74.4 & 58.2 & 81.7 & 60.2 & 84.8 & 85.4 & 65.8 & 52.4 & 53.7 & 87.0 & 72.6 & 82.2 & 79.7 & 78.6 & 64.7 & 61.6 & 88.5 & 77.6 & \multicolumn{2}{c}{75.9} \\
SeDiR & 68.7 & 81.0 & 59.6 & 88.5 & 70.1 & 91.1 & 89.1 & 67.9 & 59.7 & 63.0 & 84.6 & 72.2 & 85.0 & 83.0 & 88.4 & 76.6 & 77.7 & 90.0 & 83.5 & \multicolumn{2}{c}{81.0} \\

% Ours (category-specific)  &
% \textbf{98.7} &
% \textbf{92.7} &
% \textbf{99.5} &
% \underline{89.7} &
% \textbf{98.1 }&
% \textbf{99.7} &
% \textbf{98.1 }&
% \textbf{96.2} &
% \textbf{96.8} &
% \textbf{97.3} &
% \textbf{99.5 }&
% 85.5 &
% \textbf{99.8 }&
% \textbf{96.2} &
% \textbf{97.5} &
% \textbf{99.7} &
% \textbf{99.7} &
% \underline{96.0} &
% \underline{96.8} &
% \multicolumn{2}{c}{\textbf{97.2}} \\

\textbf{Ours} &
\textbf{99.0} & 92.4 & \textbf{99.5} & 89.6 & \textbf{98.2} & \textbf{99.6} & \underline{98.3} &
\textbf{94.0} & \textbf{96.9} &\textbf{ 97.4 }& \textbf{99.5} & 86.6 & \textbf{99.8} & \textbf{96.3} &
\textbf{97.1} &\textbf{ 99.7} & \textbf{99.7} & 95.7 & 96.7 &
\multicolumn{2}{c}{\textbf{97.2}} \\

% Ours (TF) & \textbf{99.6} & \textbf{91.2} & \textbf{98.3} & \underline{92.4} & \textbf{98.2} & \textbf{99.9} & \textbf{97.6} & \textbf{94.6 }& \textbf{97.1} & \textbf{97.3} & \textbf{99.1} & \textbf{88.7} & \textbf{99.9} & \textbf{96.8} & \textbf{95.9 }& \textbf{99.4} & \textbf{99.9} &\textbf{ 96.5} & \textbf{95.8} & \multicolumn{2}{c}{\textbf{97.0}} \\

\bottomrule
\end{tabular}%
}
\end{table*}

%% file: tables/real3d_oauroc.tex
\begin{table*}[t]
\centering
\caption{Comparison of object-level AUROC (\%) on Real3D-AD.}
\label{tab:real3dad_o_auroc}
\vspace{-1em}
\setlength{\tabcolsep}{3.5pt} % 열 간격을 살짝 줄여 깔끔하게 정렬
\renewcommand{\arraystretch}{1.15} % 행 간격을 살짝 넓혀 가독성 향상

\resizebox{\textwidth}{!}{%
\begin{tabular}{lccccccccccccc}
\toprule
Method & Airplane & Car & Candybar & Chicken & Diamond & Duck & Fish & Gemstone & Seahorse & Shell & Starfish & Toffees & Mean \\
\midrule
\multicolumn{13}{c}{\textit{Category-specific Learning}} \\ \midrule
PatchCore(FPFH) (CVPR22’) & \textbf{88.2} & 59.0 & 54.1 & 83.7 & 57.4 & 54.6 & 67.5 & 37.0 & 50.5 & 58.9 & 44.1 & 56.5 & 59.3 \\
Reg3D-AD (NeurIPS23’) & 71.6 & 69.7 & 68.5 & 85.2 & 90.0 & 58.4 & 91.5 & 41.7 & 76.2 & 58.3 & 50.6 & 82.7 & 70.4 \\
IMRNet (CVPR24’) & 76.2 & 71.1 & 75.5 & 78.0 & 90.5 & 51.7 & 88.0 & 67.4 & 60.4 & 66.5 & 67.4 & 77.4 & 72.5 \\
PO3AD (CVPR25’) & 80.4 & 65.4 & 78.5 & 68.6 & 80.1 & 82.0 & 85.9 & 69.3 & 75.6 & 80.0 & 75.8 & 77.1 & 76.5 \\
PASDF (ICCV25’) & 62.8 & \textbf{95.9} & 78.8 & 73.9 & 89.4 & 65.8 & \underline{98.9} & 63.4 & \textbf{100.0} & \textbf{85.0} & 61.7 & 86.6 & 80.2 \\
Reg2Inv (NeurIPS25’)& 81.8 & 75.8 & \textbf{100.0} & \textbf{94.4} & \textbf{100.0} & 75.0 & 67.2 & 73.5 & 53.2 & 69.2 & \underline{84.1} & 62.6 & 78.0 \\

PA3AD (PR26’) & 76.0 & 76.9 & 75.2 & 67.7 & 77.6 & 78.2 & 95.4 & 72.8 & 87.5 & 80.8 & 79.6 & 78.9 & 78.9 \\

AF3AD (ECCV26’) & 83.0 & 79.1 & 91.4 & 76.1 & \underline{99.8} & 76.4 & 96.0 & \textbf{80.9} & 82.5 & 80.8 & 83.7 & \underline{92.3} & \textbf{85.2} \\

AARD (CVPR26’) & \textbf{88.2} & 72.5 & 86.4 & \underline{87.1} & 91.7 & \underline{84.6} & 89.1 & \underline{76.5} & 80.7 & \underline{81.1} & 75.9 & 85.5 & 82.0 \\

\midrule
\multicolumn{13}{c}{\textit{Unified Learning}} \\ \midrule
MC3D-AD (IJCAI25’) & 85.0 & 74.9 & 83.0 & 71.5 & 95.5 & 83.1 & 86.5 & 56.0 & 71.6 & 80.3 & 76.6 & 73.8 & 78.2 \\
SeDiR (CVPR26’) & \underline{86.0} & 78.3 & 81.9 & 72.9 & 94.8 & \textbf{86.2} & 93.8 & 62.7 & 67.4 & 77.9 & \underline{85.4} & 84.5 & 81.0 \\

% Ours (category) &
% 68.3 & \underline{92.0} & \textbf{99.6} & \underline{85.8} & \textbf{99.9} &
% 66.1 &
% \textbf{100.0} &
% \underline{73.5} &
% \underline{99.1} &
% 38.7 &
% \textbf{95.6} &
% \textbf{96.8} &
% \textbf{84.6}\\

\textbf{Ours }&
69.1 & \underline{91.9} & \underline{99.0} & 85.6 & \underline{98.5} & 66.0 &
\textbf{100.0} & 72.3 & \underline{98.6} & 37.1 & \textbf{96.8} & \textbf{94.6} &
\underline{84.1} \\

% Ours &
% 62.5 &
% \underline{89.2} &
% \textbf{99.1} &
% \underline{82.5} &
% \textbf{100.0} &
% 73.8 &
% \textbf{100.0} &
% \textbf{76.6} &
% \underline{98.8} &
% 45.2 &
% \textbf{95.8} &
% \textbf{96.5} &
% \textbf{85.0}\\
% \midrule
% \multicolumn{13}{c}{\textit{Training-Free}} \\ \midrule
% Ours (TF) & 55.9 & 80.3 & \textbf{98.5} & 85.8 & 91.9 & 73.1 & \textbf{100.0} & 72.8 & \textbf{99.8} & 44.9 & \textbf{98.4} & \textbf{99.1} & \textbf{83.4} \\
\bottomrule
\end{tabular}%
}
\end{table*}

%% file: tables/ASN_oauroc.tex
\begin{table*}[t]
\centering
\caption{Comparison of object-level AUROC (\%) on Anomaly-ShapeNet.}
\label{tab:anomaly_shapenet_o_auroc}
\vspace{-1em}
\setlength{\tabcolsep}{2.5pt} % 열 간격을 살짝 줄여 깔끔하게 정렬
\renewcommand{\arraystretch}{1.15} % 행 간격을 살짝 넓혀 가독성 향상

\resizebox{\textwidth}{!}{%
\begin{tabular}{l|ccccccccccccccccccccc}
\toprule
Method & ashtray0 & bag0 & bottle0 & bottle1 & bottle3 & bowl0 & bowl1 & bowl2 & bowl3 & bowl4 & bowl5 & bucket0 & bucket1 & cap0 & cap3 & cap4 & cap5 & cup0 & cup1 & eraser0 & headset0 \\
\midrule
\multicolumn{22}{c}{\textit{Category-specific Learning}} \\ \midrule
Reg3D-AD & 59.7 & 70.6 & 48.6 & 69.5 & 52.5 & 67.1 & 52.5 & 49.0 & 34.8 & 66.3 & 59.3 & 61.0 & 75.2 & 69.3 & 72.5 & 64.3 & 46.7 & 51.0 & 53.8 & 34.3 & 53.7 \\
IMRNet & 67.1 & 66.0 & 55.2 & 70.0 & 64.0 & 68.1 & 70.2 & 68.5 & 59.9 & 67.6 & 71.0 & 58.0 & 77.1 & 73.7 & 77.5 & 65.2 & 65.2 & 64.3 & 75.7 & 54.8 & 72.0 \\
PO3AD & \textbf{100.0} & 83.3 & 90.0 & 93.3 & 92.6 & 92.2 & 82.9 & 83.3 & 88.1 & 98.1 & 84.9 & 85.3 & 78.7 & 87.7 & 85.9 & 79.2 & 67.0 & 87.1 & 83.3 & \underline{99.5} & 80.8 \\
PASDF & \textbf{100.0} & \underline{99.5} & \textbf{100.0} & \textbf{100.0} & \textbf{100.0} & \textbf{100.0} & 94.8 & \textbf{100.0} & \textbf{100.0} & 93.3 & 91.2 & \textbf{96.8} & 77.5 & 85.2 & 64.9 & 64.6 & 85.3 & 97.1 & 85.7 & 95.2 & \textbf{100.0} \\
Reg2Inv & 90.0 & \textbf{100.0} & \textbf{100.0} & \textbf{100.0} & \textbf{100.0} & \textbf{100.0} & 80.7 & 65.6 & 58.5 & 85.2 & 81.8 & 81.3 & \underline{90.2} & 65.9 & 86.3 & 68.1 & 90.2 & 73.3 & 93.3 & \textbf{100.0} & \textbf{100.0} \\
PA3AD & \textbf{100.0} & 93.8 & \underline{98.1} & 93.3 & 97.1 & 98.9 & 89.6 & 95.6 & 90.4 & \underline{98.9} & 92.6 & \textbf{96.8} & 89.5 & \underline{94.4} & \underline{93.3} & 90.5 & \textbf{92.6} & \textbf{100.0} & \underline{95.7} & \textbf{100.0} & \textbf{100.0} \\
AF3AD & \underline{99.7} & 89.7 & 97.9 & \underline{99.5} & 97.9 & \underline{99.0} & 83.6 & \underline{96.6} & 96.4 & 93.8 & 90.0 & 92.6 & 88.6 & 93.1 & 84.6 & 92.3 & \underline{91.9} & 98.6 & 87.4 & 97.6 & \underline{98.9}\\

\midrule
\multicolumn{22}{c}{\textit{Unified Learning}} \\ \midrule
MC3D-AD & 96.2 & 80.5 & 79.5 & 70.9 & 75.6 & 93.0 & \underline{97.8} & 71.9 & 88.5 & 91.1 & 75.4 & 89.8 & 78.4 & 79.3 & 70.1 & 83.5 & 76.1 & 74.3 & 95.2 & 77.6 & 86.2 \\
SeDiR & 97.6 & 88.6 & 92.9 & 91.6 & \underline{98.4} & 95.9 & 95.6 & 92.6 & \underline{96.7} & 98.5 & \textbf{97.9} & 91.1 & \textbf{93.3} & \textbf{98.5} & \textbf{98.9} & \textbf{99.6} & 87.4 & \underline{99.5} & \textbf{100.0} & 66.7 & 84.9 \\

\textbf{Ours} &
\textbf{100.0 }& 98.1 & \textbf{100.0} & \textbf{100.0} & \textbf{100.0} & \textbf{100.0} &\textbf{ 98.9} &
94.1 & \textbf{100.0} & \textbf{100.0} & \underline{94.0} & \underline{96.5} & 88.9 & 88.5 &
90.2 & \underline{94.0} & 91.2 & \textbf{100.0} & \textbf{100.0} & \textbf{100.0} & \textbf{100.0} \\

\midrule \midrule
Method & headset1 & helmet0 & helmet1 & helmet2 & helmet3 & jar0 & phone & shelf0 & tap0 & tap1 & vase0 & vase1 & vase2 & vase3 & vase4 & vase5 & vase7 & vase8 & vase9 & \multicolumn{2}{c}{Mean} \\
\midrule
\multicolumn{22}{c}{\textit{Category-specific Learning}} \\ \midrule
Reg3D-AD & 61.0 & 60.0 & 38.1 & 61.4 & 36.7 & 59.2 & 41.4 & 68.8 & 67.6 & 64.1 & 48.6 & 70.2 & 60.5 & 65.0 & 50.0 & 65.0 & 46.2 & 62.0 & 59.4 & \multicolumn{2}{c}{57.2} \\
IMRNet & 67.6 & 59.7 & 60.0 & 64.1 & 57.3 & 78.0 & 75.5 & 60.3 & 67.6 & 69.6 & 53.3 & 75.7 & 61.4 & 70.0 & 52.4 & 67.6 & 63.5 & 63.0 & 59.4 & \multicolumn{2}{c}{66.1} \\
PO3AD & 92.3 & 76.2 & 96.1 & 86.9 & 75.4 & 86.6 & 77.6 & 57.3 & 74.5 & 68.1 & 85.8 & 74.2 & 95.2 & 82.1 & 67.5 & 85.2 & 96.6 & 73.9 & 83.0 & \multicolumn{2}{c}{83.9} \\
PASDF & 79.5 & 81.2 & 93.8 & 76.5 & 84.6 & \textbf{100.0} & \textbf{100.0} & 71.3 & 88.2 & 79.3 & \textbf{100.0} & 92.9 & \textbf{100.0} & 80.6 & \underline{91.2} & \textbf{100.0} & \textbf{100.0} & \underline{92.4} & 83.6 & 
\multicolumn{2}{c}{90.0} \\
Reg2Inv & 84.3 & 81.7 & \underline{98.6} & 87.5 & 87.6 & \textbf{100.0} & \textbf{100.0} & 57.7 & \textbf{94.8} & 80.4 & \underline{99.6} & 60.5 & \textbf{100.0} & 84.5 & 81.8 & \textbf{100.0} & 64.3 & 81.8 & 87.3 & \multicolumn{2}{c}{86.1}  \\
PA3AD & \underline{98.1} & 80.3 & \textbf{100.0} & \underline{90.7} & 87.6 & 95.2 & 86.2 & 70.4 & 92.4 & 78.2 & 97.5 & 90.5 & 98.1 & \underline{91.8} & 78.2 & \underline{98.1} & \textbf{100.0} & \textbf{93.3} & \textbf{98.4} & \multicolumn{2}{c}{\underline{93.3}} \\

AF3AD & 96.0 & 84.8 & 83.0 & \textbf{91.1} & 82.7 & 94.3 & \underline{97.4} & 72.2 & 82.8 & 85.4 & 93.3 & 86.1 & \underline{98.3} & \textbf{92.5} & 88.4 & 89.9 & \underline{98.6} & 86.9 & 85.9 & \multicolumn{2}{c}{ 91.5} \\

\midrule
\multicolumn{22}{c}{\textit{Unified Learning}} \\ \midrule
MC3D-AD & 88.6 & 67.2 & \textbf{100.0} & 60.9 & \underline{97.9} & \underline{97.1} & 91.9 & 84.1 & \underline{94.5} & \textbf{97.0} & 79.5 & 85.7 & 92.9 & 76.1 & 87.6 & 76.1 & 93.8 & 67.0 & 73.6 & \multicolumn{2}{c}{84.2} \\
SeDiR & 89.0 & \textbf{96.5} & \textbf{100.0} & 87.0 & \textbf{100.0} & \textbf{100.0} & 90.5 & \textbf{88.7} & 92.7 & \underline{89.3} & 88.8 & \underline{97.1} & 97.6 & 78.8 & \textbf{92.4} & 94.8 & \textbf{100.0} & 87.3 & \underline{94.2} & \multicolumn{2}{c}{\underline{93.3}} \\

\textbf{Ours}&
\textbf{100.0} & \underline{87.8} & \textbf{100.0} & 84.6 & 90.6 & \textbf{100.0} & 91.4 &
\underline{84.9} & 82.4 & 85.9 & \textbf{100.0} & \textbf{100.0} & \textbf{100.0} & 89.1 &
82.1 & \textbf{100.0} & \textbf{100.0} & 88.8 & 87.9 &
\multicolumn{2}{c}{\textbf{94.8}} \\

\bottomrule
\end{tabular}%
}
\end{table*}

%% file: tables/components_plus_seed.tex
\begin{table*}[t]
\centering
\small
\caption{
Ablation studies and additional analyses.
O/P denotes object-level and point-level AUROC (\%), respectively;
ASN denotes Anomaly-ShapeNet.
(a) Model components.
(b) Number of equilibrium scales $J$.
(c) Single-band and multiscale responses.
(d) Cross-dataset transfer without retraining versus target-trained models.
(e) Object-level aggregation (O-AUROC).
(f) Covariance-swap test:
rate (\%) at which a region's own covariance gives lower
held-out normal NLL than its matched partner's,
with means fixed and categories equally weighted.
}
\label{tab:combined_ablation_all}

% (a) Components Ablation
\begin{subtable}[t]{0.35\linewidth}
\centering
\caption{Components ablation.}
\small
\vspace{-0.5em}
\label{tab:ablation_components}
\setlength{\tabcolsep}{4pt}
\renewcommand{\arraystretch}{1.28}
\resizebox{\linewidth}{!}{%
\begin{tabular}{lcc}
\toprule
\textbf{Setting} & \textbf{Real3D-AD} & \textbf{ASN} \\
\midrule
w/o Equilibrium responses & 72.3 / 80.2 & 93.7 / 93.6 \\
w/o Geometry conditioning & 76.6 / 91.4 & 92.9 / 96.9 \\
w/o Full covariance & 82.5 / 92.0 & 93.3 / 97.0 \\
\midrule
\textbf{Full model} & \textbf{84.1 / 92.7} & \textbf{94.8 / 97.2} \\
\bottomrule
\end{tabular}%
}
\end{subtable}
\hfill
%
% (b) Band Count Ablation
\begin{subtable}[t]{0.26\linewidth}
\centering
\caption{Number of scales.}
\vspace{-0.5em}
\label{tab:band_count_ablation}
\setlength{\tabcolsep}{4pt}
\renewcommand{\arraystretch}{1.40}
\resizebox{\linewidth}{!}{%
\begin{tabular}{lcc}
\toprule
\textbf{Setting} & \textbf{Real3D-AD} & \textbf{ASN} \\
\midrule
$J=2$ & 84.2 / 92.3 & 94.6 / 97.0 \\
$J=3$ (Ours) & 84.1 / 92.7 & 94.8 / 97.2 \\
$J=4$ & 83.8 / 92.5 & 94.8 / 97.1 \\
$J=5$ & 83.6 / 92.0 & 94.5 / 96.8 \\
\bottomrule
\end{tabular}%
}
\end{subtable}
\hfill
%
% (c) Single-band Responses
\begin{subtable}[t]{0.30\linewidth}
\centering
\caption{Single-band responses.}
\vspace{-0.5em}
\label{tab:five_band}
\small
\setlength{\tabcolsep}{4pt}
\renewcommand{\arraystretch}{0.4}
\resizebox{\linewidth}{!}{%
\begin{tabular}{lcc}
\toprule
\textbf{Setting} & \textbf{Real3D-AD} & \textbf{ASN} \\
\midrule
$b_0$ & 83.3 / 86.6 & 93.9 / 92.2 \\
$b_1$ & 83.6 / 89.5 & 93.4 / 93.7 \\
$b_2$ & 81.4 / 88.5 & 94.0 / 94.6 \\
$b_3$ & 79.1 / 86.6 & 92.7 / 92.8 \\
\midrule
Ours & 84.1 / 92.7 & 94.8 / 97.2 \\
\bottomrule
\end{tabular}%
}
\end{subtable}

\par\vspace{1.2em}

% (d) Cross-Dataset Generalization
\begin{subtable}[t]{0.36\linewidth}
\centering
\caption{Cross-dataset generalization.}
\label{tab:cross_dataset}
\vspace{-0.5em}
\small
\setlength{\tabcolsep}{6pt}
\renewcommand{\arraystretch}{1.8}
\resizebox{\linewidth}{!}{%
\begin{tabular}{lcc}
\toprule
\textbf{Source $\rightarrow$ Target} &
\textbf{Transferred (O / P)} &
\textbf{Target-trained (O / P)} \\
\midrule
ASN $\rightarrow$ Real3D-AD
    & 74.4 / 90.7 & 84.1 / 92.7 \\
Real3D-AD $\rightarrow$ ASN
    & 94.4 / 97.1 & 94.8 / 97.2 \\
\bottomrule
\end{tabular}%
}
\end{subtable}
\hfill
% (e) Object-level Aggregation Sensitivity
\begin{subtable}[t]{0.28\linewidth}
\centering
\caption{Object-level aggregation.}
\label{tab:aggregation_sensitivity}
\vspace{-0.5em}
\small
\setlength{\tabcolsep}{6pt}
\renewcommand{\arraystretch}{0.65}
\resizebox{\linewidth}{!}{%
\begin{tabular}{lcc}
\toprule
\textbf{Aggregation} &
\textbf{Real3D-AD } &
\textbf{ASN} \\
\midrule
Max & 84.91 & 94.45 \\
Top 0.5\% & 84.25 & 94.85 \\
Top 1\% (Ours) & 84.12 & 94.75 \\
Top 5\% & 82.12 & 94.08 \\
% Mean & 79.11 & 92.02 \\
\bottomrule
\end{tabular}%
}
\end{subtable}
\hfill
% (e) V + H Matched-pair Analysis
\begin{subtable}[t]{0.30\linewidth}
\centering
\caption{Covariance-swap test.}
\label{tab:vh_matched_pairs}
\vspace{-0.5em}
\small
\setlength{\tabcolsep}{6pt}
\renewcommand{\arraystretch}{0.95}
\resizebox{\linewidth}{!}{%
\begin{tabular}{lcc}
\toprule
\textbf{Region pairs} & \textbf{Real3D-AD} & \textbf{ASN} \\
\midrule
No conditioning & 50.0\% & 50.0\% \\
All pairs & 81.8\% & 76.9\% \\
Variation ratio $\geq 2$ & 77.1\% & 74.2\% \\
\bottomrule
\end{tabular}%
}
\end{subtable}

\end{table*}

%% file: tables/revision_sub1.tex
\begin{table*}[t]
\centering
\small
\caption{
Alternative representations and sensitivity to matching thresholds.
O/P denotes object-level and point-level AUROC (\%);
SP: screened-Poisson; ASN: Anomaly-ShapeNet.
(a) compares response representations under the same scorer.
(b) evaluates sensitivity to matching thresholds.
Energy-gap and Magnitude-only report pairwise win rates (\%),
and Gain denotes their difference in percentage points (pp).
The default setting is shown in bold.
}
\label{tab:representation_robustness}

% (a) Alternative Representations
\begin{subtable}[t]{0.50\linewidth}
\centering
\caption{Alternative representations.}
\label{tab:alternative_representations}
\vspace{-0.5em}
\small
\setlength{\tabcolsep}{6pt}
\renewcommand{\arraystretch}{0.82}
\resizebox{\linewidth}{!}{%
\begin{tabular}{lcc}
\toprule
\textbf{Representation} &
\textbf{Real3D-AD} &
\textbf{ASN} \\
\midrule
Residual only
    & 72.3 / 80.2 & 93.7 / 93.6 \\
Gradient
    & 83.8 / 85.0 & 94.4 / 95.7 \\
Laplacian
    & 72.4 / 81.9 & 88.9 / 93.7 \\
SP smoothing stack
    & 74.2 / 88.9 & 94.3 / 96.6 \\
Heat-kernel differences
    & 81.4 / 90.1 & 93.5 / 96.9 \\
Geodesic Gaussian DoG
    & 81.2 / 90.1 & 93.6 / 96.8 \\
Spectral graph wavelets
    & 76.9 / 87.3 & 93.7 / 96.7 \\
\midrule
\textbf{SP bands (Ours)}
    & \textbf{84.1 / 92.7}
    & \textbf{94.8 / 97.2} \\
\bottomrule
\end{tabular}%
}
\end{subtable}
\hfill
%
% (b) Matching Threshold Sensitivity
\begin{subtable}[t]{0.48\linewidth}
\centering
\caption{Matching threshold sensitivity.}
\label{tab:matching_threshold_sensitivity}
\vspace{-0.5em}
\small
\setlength{\tabcolsep}{4pt}
\renewcommand{\arraystretch}{1.65}
\resizebox{\linewidth}{!}{%
\begin{tabular}{ccc|cccc}
\toprule
$\rho_{\max}$ &
$d_{h,\max}$ &
$\|\Delta\eta\|_{\max}$ &
Pairs &
Energy-gap &
Magnitude-only &
Gain\\
\midrule
1.10 & 0.50 & 0.05 & 168 & 91.7 & 58.9 & 32.7 \\
\textbf{1.25} & \textbf{0.50} & \textbf{0.05} &
\textbf{221} & \textbf{92.8} & \textbf{60.6} & \textbf{32.1} \\
1.50 & 0.50 & 0.05 & 293 & 93.2 & 62.5 & 30.7 \\
1.25 & 0.25 & 0.05 & 219 & 92.7 & 61.6 & 31.1 \\
1.25 & 1.00 & 0.05 & 223 & 92.4 & 60.5 & 31.8 \\
1.25 & 0.50 & 0.10 & 223 & 92.4 & 59.2 & 33.2 \\
\bottomrule
\end{tabular}%
}
\end{subtable}

\end{table*}

%% file: tables/app_analysis.tex
\begin{table*}[t]
\centering
\small
\caption{Sensitivity to nominal-reference selection, neighborhood size $K$, and comparison of computational cost.
(a) evaluates nominal-reference selection (mean $\pm$ standard deviation of AUROC (\%) across five seeds).
(b) varies the geometry descriptor's neighborhood size $K$.
(c) compares computational cost in parameters and FLOPs.}
\label{tab:combined_sensitivity_cost}

% (a) Nominal-Reference Selection
\begin{subtable}[t]{0.38\linewidth}
\centering
\caption{Nominal-reference selection.}
\small
\vspace{-0.5em}
\label{tab:seed_sensitivity}
\setlength{\tabcolsep}{4pt}
\renewcommand{\arraystretch}{1.55}
\resizebox{\linewidth}{!}{
\begin{tabular}{cccc}
\toprule
\multicolumn{2}{c}{Real3D-AD} & \multicolumn{2}{c}{AnomalyShapeNet} \\
\cmidrule(lr){1-2} \cmidrule(lr){3-4}
O-AUROC & P-AUROC & O-AUROC & P-AUROC \\
\midrule
84.1 $\pm$ 0.0367 & 92.7 $\pm$ 0.0388 & 94.8 $\pm$ 0.0270 & 97.2 $\pm$ 0.0042 \\
\bottomrule
\end{tabular}
}
\end{subtable}
\hfill
% (b) Neighborhood Size K
\begin{subtable}[t]{0.28\linewidth}
\centering
\caption{Neighborhood size $K$.}
\vspace{-0.5em}
\label{tab:geometry_descriptor_ablation}
\setlength{\tabcolsep}{4pt}
\renewcommand{\arraystretch}{1.05}
\resizebox{\linewidth}{!}{
\begin{tabular}{lcc}
\toprule
\textbf{Setting} & \textbf{Real3D-AD} & \textbf{AnomalyShapeNet} \\
\midrule
$K=128$  & 81.9 / 92.3 & 94.1 / 97.0 \\
$K=256$  & 82.8 / 92.4 & 94.0 / 97.0 \\
$K=512$  & 84.1 / 92.7 & 94.8 / 97.2 \\
$K=1024$ & 83.6 / 92.0 & 94.5 / 96.8 \\
\bottomrule
\end{tabular}
}
\end{subtable}
\hfill
% (c) Computational Cost
\begin{subtable}[t]{0.31\linewidth}
\centering
\caption{Computational cost.}
\vspace{-0.5em}
\label{tab:computational_cost}
\small
\setlength{\tabcolsep}{4pt}
\renewcommand{\arraystretch}{1.10}
\resizebox{\linewidth}{!}{
\begin{tabular}{lcc}
\toprule
\textbf{Method} & \textbf{Parameters (M)} & \textbf{FLOPs (G)} $\downarrow$\\
\midrule
MC3D-AD & 34.16 & 439.21 \\
SeDiR & 33.25 & 508.25 \\
Ours & 0.005262 & 259.78 \\
\bottomrule
\end{tabular}
}
\end{subtable}

\end{table*}

%% file: tables/random_seed_category.tex
\begin{table}[t]
\centering
\small
\setlength{\tabcolsep}{6pt}
\renewcommand{\arraystretch}{1.1}
\caption{
Random-seed sensitivity on Real3D-AD.
Results are reported as mean $\pm$ sample standard deviation
across three runs.
For the Macro row, we first average over the twelve categories
within each run, then compute the mean and standard deviation
across runs.
O/P denotes object-level and point-level AUROC (\%).
}
\label{tab:random_seed_sensitivity}
\resizebox{0.5\linewidth}{!}{%
\begin{tabular}{lccc}
\toprule
\textbf{Category} &
\textbf{Baseline O/P} &
\textbf{O mean $\pm$ SD} &
\textbf{P mean $\pm$ SD} \\
\midrule
Airplane  & 69.12 / 88.60   & 67.92 $\pm$ 2.26   & 87.81 $\pm$ 0.93 \\
Candybar  & 98.96 / 98.19   & 99.11 $\pm$ 0.75   & 97.65 $\pm$ 0.85 \\
Car       & 91.92 / 98.22   & 91.55 $\pm$ 0.68   & 98.02 $\pm$ 0.28 \\
Chicken   & 85.61 / 92.29   & 84.37 $\pm$ 1.38   & 90.28 $\pm$ 2.38 \\
Diamond   & 98.48 / 97.22   & 98.57 $\pm$ 0.39   & 97.88 $\pm$ 0.65 \\
Duck      & 66.04 / 89.86   & 65.42 $\pm$ 0.71   & 89.63 $\pm$ 0.23 \\
Fish      & 100.00 / 99.52  & 100.00 $\pm$ 0.00  & 99.18 $\pm$ 0.32 \\
Gemstone  & 72.28 / 86.94   & 71.04 $\pm$ 1.54   & 86.04 $\pm$ 1.10 \\
Seahorse  & 98.56 / 98.87   & 99.07 $\pm$ 0.81   & 98.81 $\pm$ 0.07 \\
Shell     & 37.06 / 66.48   & 43.67 $\pm$ 8.66   & 65.82 $\pm$ 1.43 \\
Starfish  & 96.80 / 97.71   & 96.55 $\pm$ 1.99   & 97.55 $\pm$ 0.24 \\
Toffees   & 94.56 / 98.65   & 92.83 $\pm$ 3.34   & 97.86 $\pm$ 0.70 \\
\midrule
\textbf{Macro}
    & \textbf{84.12 / 92.71}
    & \textbf{84.18 $\pm$ 0.16}
    & \textbf{92.21 $\pm$ 0.53} \\
\bottomrule
\end{tabular}%
}
\end{table}

%% file: shell_registration_failure.tex
\begin{table*}[t]
\centering
\small
\caption{
Shell analysis on Real3D-AD.
(a) compares object-score ordering and object-level AUROC.
A/N is the median anomalous score divided by the median normal score.
For the remaining eleven categories, scores are pooled for this ratio,
whereas O-AUROC is category-macro averaged.
(b) aggregates recovery over six initial-pose perturbations,
using five normal and five anomalous queries per category.
Recovery requires both rotation error at most $1^\circ$ and translation
error at most $0.5\%D$ relative to the same query's unperturbed
registration, where $D$ is the nominal bounding-box diagonal. 
The six perturbations are rotations of $15^\circ$, $45^\circ$,
and $90^\circ$, and translations of $1\%D$, $5\%D$, and $10\%D$.
}
\label{tab:shell_failure_analysis}

% (a) Score Separation
\begin{subtable}[t]{0.54\linewidth}
\centering
\caption{Anomaly-score separation.}
\label{tab:shell_score_separation}
\vspace{-0.5em}
\small
\setlength{\tabcolsep}{4pt}
\renewcommand{\arraystretch}{1.5}
\resizebox{\linewidth}{!}{%
\begin{tabular}{lccc}
\toprule
\textbf{Group} &
\textbf{Normal / anomalous scans} &
\textbf{Median-score ratio (A/N)} &
\textbf{O-AUROC (\%)} \\
\midrule
Shell
    & 52 / 48 & 0.63 & 37.1 \\
Remaining 11 categories
    & 552 / 554 & 14.04 & 88.4 \\
\bottomrule
\end{tabular}%
}
\end{subtable}
\hfill
%
% (b) Registration Recovery
\begin{subtable}[t]{0.44\linewidth}
\centering
\caption{Registration recovery.}
\label{tab:shell_registration_recovery}
\vspace{-0.5em}
\small
\setlength{\tabcolsep}{6pt}
\renewcommand{\arraystretch}{1.0}
\resizebox{\linewidth}{!}{%
\begin{tabular}{lcc}
\toprule
\textbf{Group} &
\textbf{Recovered / total trials} &
\textbf{Recovery rate (\%)} \\
\midrule
All 12 categories
    & 704 / 720 & 97.8 \\
Shell
    & 45 / 60 & 75.0 \\
Remaining 11 categories
    & 659 / 660 & 99.8 \\
\bottomrule
\end{tabular}%
}
\end{subtable}

\end{table*}